\documentclass[letterpaper]{article}
\usepackage{aaai}           
\usepackage{fixbib}    
\usepackage{multirow}
\usepackage{times}
\usepackage{helvet}
\usepackage{courier}
\usepackage[hyphens]{url}
\usepackage{graphicx}
\usepackage{subcaption}
\usepackage{booktabs}
\usepackage{amsmath}
\usepackage{amssymb}
\usepackage[ruled,vlined,linesnumbered]{algorithm2e}
\graphicspath{{figures/}}    
\usepackage{xcolor}
\usepackage{amsthm}
\newtheorem{Lemma}{Lemma}

\title{Stability-Guided Multi-Agent Deep Reinforcement Learning for Communication-Efficient and Safety-Constrained Consensus}

\author{
Muhammad Ibrahim, Atefeh Termehchi, Ekram Hossain\\
Department of Electrical and Computer Engineering\\
University of Manitoba\\
Winnipeg, Manitoba, Canada\\
}
\usepackage{siunitx}

\newcommand{\sep}{\kern2.5pt\textbar\kern2.5pt}

\nocopyright
\begin{document}

\maketitle

\begin{abstract}
Two key challenges in multi-agent deep reinforcement learning (MADRL) are achieving consensus and ensuring safe behavior, such as collision avoidance, throughout system operation. Consensus requires repeated local information exchange among neighboring agents, which can impose substantial communication overhead and implementation cost. This paper introduces DHiDRL, a distributed hierarchical MADRL framework for safe and communication-efficient region consensus, in which each agent independently implements a two-level decision-making architecture using only local observations. The upper-level policy selects sparse, time-varying communication links subject to a windowed algebraic-connectivity constraint, while the lower-level policy controls agent motion subject to a collision-avoidance constraint. We further prove that satisfaction of each agent's local connectivity condition implies the corresponding global connectivity bound. Robotarium and quadrotor experiments show that DHiDRL cuts total communication per successful consensus task by 22–37\% relative to full communication, while maintaining and restoring windowed connectivity and lowering the safety-violation rate for larger teams.

\end{abstract}

\section{Introduction}
Multi-agent deep reinforcement learning (MADRL) is a promising framework for cooperative autonomous systems, with applications in video games~\cite{berner2019dota}, traffic control~\cite{wu2020multi}, and multi-robot systems~\cite{orr2023multi}. Many such applications require consensus on a common state, such as a shared position, target, or sensed value, which depends on information propagation across the agent network. Centralized-training-with-decentralized-execution methods, including MADDPG~\cite{lowe2017multi}, MAPPO~\cite{yu2022surprising}, and QMIX~\cite{rashid2020monotonic}, exploit centralized information during training but rely on local information during execution. The resulting partial observability can create uncertainty about teammates and hinder coordination. Inter-agent communication alleviates this limitation but consumes network and energy resources, motivating selective and structured information exchange. PMAC~\cite{meng2024pmac} learns directed communication topologies and personalized messages through centralized training, using multiple communication rounds to coordinate actions. COCOM~\cite{li2025efficient} uses global training information to teach agents to infer latent team representations locally, supplemented by gated broadcasts. ExpoComm~\cite{li2025exponential} uses predefined exponential communication schedules and learned message memory to relay information across agents over time. For consensus tasks, these advances motivate adaptive communication strategies learned through local updates, without requiring a centralized critic or estimation of a shared latent team state. A key challenge is to guide link selection using locally computable conditions that imply sufficient network connectivity over time while accounting for communication costs.

Collision avoidance introduces an additional challenge: communication-efficient coordination must also account for physical risk. Reward penalties~\cite{oubbati2021dispatch} treat constraint violations as soft costs, allowing them to be traded against task rewards even in safety-critical applications. Safe DRL addresses this challenge by incorporating theoretical guidance into policy learning to control recognized hazards and achieve an acceptable level of risk~\cite{gu2024review}. Representative approaches include constrained DRL~\cite{achiam2017constrained}, log-barrier methods~\cite{usmanova2024log}, and data-driven uniformly ultimately bounded (UUB) stability-based DRL~\cite{han2021reinforcement}. UUB-based DRL provides a model-free approach to incorporating stability-oriented guidance into policy optimization through sampled Lyapunov-decrease conditions. These conditions encourage recovery toward a prescribed admissible region following disturbances or constraint violations; the theoretical recovery guarantees remain conditional on the required Lyapunov comparison and decrease assumptions. Building on the single-agent framework in~\cite{han2021reinforcement}, Termehchi \emph{et al.} developed distributed MADRL with UUB-based cooperative collision-avoidance constraints~\cite{termehchi2024distributed}, assuming fully connected communication. Gu \emph{et al.}~\cite{gu2023safe} propose safe multi-agent constrained policy optimization (MACPO), using sequential policy updates to optimize cooperative performance subject to expected cumulative-cost constraints. Although relevant to safe multi-robot control, MACPO does not jointly optimize sparse communication topology. Learning communication links alongside motion introduces an additional coupling: link decisions change the information available for control, which can affect both consensus and collision risk. This motivates jointly optimizing communication and motion while accounting for connectivity, physical risk, and communication cost.

Accordingly, we propose DHiDRL, a distributed hierarchical MADRL framework that jointly learns inter-agent communication and motion control. Each actor uses locally available information: the upper-level policy selects time-varying communication links under a windowed-connectivity constraint, while the lower-level policy pursues region consensus under a collision-risk constraint. The main contributions are as follows:
\begin{itemize}
\item We formulate communication-efficient region consensus with collision-risk constraints as a constrained partially observable Markov game and develop a distributed hierarchical learning framework. The two policy levels jointly address communication cost and motion control, with each agent constructing its local topology estimate from its own communication links and adjacency information received from its one-hop neighbors.

\item We establish a local-to-global windowed-connectivity certificate for sparse, time-varying communication graphs. We prove that satisfaction of all agents' local spectral conditions implies the corresponding global connectivity bound. 

\item We evaluate DHiDRL in Quadrotor and Robotarium simulators, examining communication cost, global region consensus, connectivity satisfaction, collision risk, and resilience to communication-link failures. We complement these metrics with post-training reliability testing.%
\end{itemize}
\section{Background}
\subsection{Constrained Partially Observable Markov Games}
A cooperative multi-agent decision-making problem under partial
observability and safety constraints can be modeled as a
constrained partially observable Markov game:
\begin{equation}
\mathcal{M}
=
\left(
\mathcal{I},
\mathcal{S},
\{\mathcal{O}_i\}_{i\in\mathcal{I}},
\{\mathcal{A}_i\}_{i\in\mathcal{I}},
P,
O,
\{R_i\}_{i\in\mathcal{I}},
\{C_i\}_{i\in\mathcal{I}},
\gamma
\right),
\label{Markov game}
\end{equation}
where $\mathcal{I}=\{1,\ldots,N\}$ is the set of agents,
$\mathcal{S}$ is the global state space, and $\mathcal{O}_i$ and
$\mathcal{A}_i$ are the local observation and action spaces of agent
$i$, respectively. The joint action space is
\(
\mathcal{A}
=
\prod_{i\in\mathcal{I}}\mathcal{A}_i.
\)
At time $t$, agent $i$ selects an action
$a_i^t\in\mathcal{A}_i$, and the corresponding joint action is
\(
\mathbf{a}^t
=
(a_1^t,\ldots,a_N^t)
\in\mathcal{A}.
\)
The transition kernel
$P(s^{t+1}\mid s^t,\mathbf{a}^t)$ determines the next-state
distribution, while the observation kernel
$O(\mathbf{o}^t\mid s^t)$ determines the agents' local observations,
where $\mathbf{o}^t=(o_1^t,\ldots,o_N^t)$ and
$o_i^t\in\mathcal{O}_i$.
The functions
$R_i$ and
$C_i\geq 0$
denote the local reward and constraint cost of agent $i$,
respectively.
At time $t$, agent $i$ receives a local observation $o_i^t$ and
selects an action according to a decentralized policy
\(
a_i^t\sim\pi_i(\cdot|o_i^t).
\)
The joint policy is denoted by
$\boldsymbol{\pi}=\pi_1\times\cdots\times\pi_N$. The objective is to maximize the expected discounted team return defined by the rewards ${R_i}$ while satisfying the prescribed constraints ${C_i}$.
\subsection{Data-Driven Uniformly Ultimate Bounded Stability}
Uniformly ultimate boundedness (UUB) stability characterizes systems
whose trajectories enter a prescribed bounded region within finite
time and remain inside that region thereafter. Unlike asymptotic
stability, UUB stability does not require convergence to a single
equilibrium point. Instead, it ensures that the system eventually
remains within an admissible operating region, making it suitable for learning problems with critical constraints.
For agent $i$, let $C_i(o_i,\mathbf{a})\geq 0$ denote its critical
constraint function, and define its expected value under the joint
policy $\boldsymbol{\pi}$ as:
\(
C_i^{\boldsymbol{\pi}}(o_i)
=
\mathbb{E}_{\mathbf{a}\sim\boldsymbol{\pi}}
\left[C_i(o_i,\mathbf{a})\right].
\)
Given a prescribed threshold $\zeta_i>0$, the corresponding inadmissible set
is \(\Delta_i
=
\left\{
o_i\in\mathcal{S}:
C_i^{\boldsymbol{\pi}}(o_i)\geq\zeta_i
\right\}.\)
Sufficient conditions for data-driven UUB stability can be established
using a positive Lyapunov function $LP_i(s)$
\cite{han2021reinforcement}. First, the Lyapunov function must be
bounded above and below by the expected critical constraint:
\begin{equation}
\alpha_{1,i} C_i^{\boldsymbol{\pi}}(o_i)
\leq
LP_i(o_i)
\leq
\alpha_{2,i} C_i^{\boldsymbol{\pi}}(o_i),
\quad
\forall o_i\in\mathcal{S},
\label{bound}
\end{equation}
where $\alpha_{1,i},\alpha_{2,i}>0$. This condition ensures that
$LP_i(o_i)$ consistently reflects the magnitude of the critical constraint.
The second condition requires the expected Lyapunov variation over
sampled trajectories to be negative within the inadmissible set:
\begin{align}
&\mathbb{E}_{o_i\sim\mu_T}
\Big[
\mathbb{E}_{o_i'\sim P_{\boldsymbol{\pi}}(\cdot|o_i)}
\left[
LP_i(o_i')\mathbf{1}_{\Delta_i}(o_i')
\right]
-
LP_i(o_i)\mathbf{1}_{\Delta_i}(o_i)
\Big] \nonumber \\ 
&\hspace{1.2cm}
<
-\alpha_{3,i}
\mathbb{E}_{s\sim\mu_T}
\left[
C_i^{\boldsymbol{\pi}}(o_i)
\mathbf{1}_{\Delta_i}(o_i)
\right],
\label{uub-con}
\end{align}
where $\alpha_{3,i}>0$, $\mu_T$ is the average state distribution over
the sampled trajectory, and $\mathbf{1}_{\Delta_i}(o_i)$ is the indicator
function of the inadmissible set. The indicator function restricts the
stability condition to states in which the constraint exceeds
its prescribed threshold. The condition requires the Lyapunov
value to decrease, on average, while the system is in the inadmissible
region, driving it toward the admissible region.
\subsection{Consensus and Windowed Connectivity}
Let $x_i(t)\in\mathbb{R}^{q}$ denote a physical state of agent $i$. Generally, consensus is defined as the convergence of all agents’ physical states to a common value, i.e.,
\(
\|x_i(t)-x_j(t)\|\rightarrow 0,
\forall i,j\in\mathcal{I}.
\)
To support consensus, agents must exchange their physical-state
information over a communication network. Inter-agent communication is
represented by a time-varying undirected graph
$\mathcal{G}_t=(\mathcal{V},\mathcal{E}_t)$, where
$\mathcal{V}=\mathcal{I}$ is the set of agents and $(i,j)\in\mathcal{E}_t$ indicates that agents $i$ and $j$ exchange information at time $t$. Requiring every instantaneous graph
$\mathcal{G}_t$ to be connected may result in unnecessarily dense
communication. To reduce this overhead, individual graphs are allowed
to be sparse or temporarily disconnected, while connectivity is
evaluated over a horizon of $H$ time steps. Let aggregated graph over a window of $H$ time steps, ${\mathcal G}_{H}(t)$, is the graph whose edge set is the union of all communication links established during that window. %
In addition, let $B_t=[b_{ij}(t)]\in\{0,1\}^{N\times N}$ denote the symmetric
adjacency matrix, where $b_{ij}(t)=1$ if
$(i,j)\in\mathcal{E}_t$ and $b_{ij}(t)=0$ otherwise. The corresponding
graph Laplacian is
\(
L_t=D_t-B_t,
\)
where $D_t=\operatorname{diag}(d_1(t),\ldots,d_N(t))$ is the degree matrix, $d_i(t)=\sum_j b_{ij}(t)$.
The aggregated Laplacian over this horizon is
\(
L_H(t)=\sum_{k=t-H+1}^{t}L_k.
\)
The windowed-connectivity constraint is \cite{ren2008distributed}:
\(\lambda_2\!\left(L_H(t)\right)
\geq
\underline{\lambda}>0,\)
where $\lambda_2(\cdot)$ denotes the second-smallest eigenvalue of the
aggregated Laplacian and $\underline{\lambda}$ specifies the minimum
required connectivity level over the window of $H$ time steps. Specifically, the quantity $\lambda_2(L_H(t))$ characterizes the connectivity of the
aggregated communication graph over the horizon of $H$ time steps and its capability to
support network-wide information propagation. A positive value implies
that the union of the communication graphs over $H$ time steps is
connected, so every agent is connected to the rest of the network
through a direct or multi-hop path. A larger value indicates stronger
aggregate connectivity, associated with more frequent or redundant
communication paths. %

\section{Model}\label{sec:problem}
\subsection{System Overview}\label{sec:problem-overview}
We consider $N$ agents that cooperate to achieve region consensus while
maintaining safe inter-agent distances using only locally available
information. Let $x_i(t)\in\mathbb{R}^{q}$ denote the position of agent
$i$ at time $t$, and define the network centroid as \(
\bar{x}(t) =\frac{1}{N}
\sum_{i=1}^{N} x_i(t).\) Here, consensus is defined:
\begin{equation}
\|x_i(t)-\bar{x}(t)\|
\leq
R_{\mathrm{region}},
\qquad
\forall i\in\mathcal{I},
\label{eq:region-consensus-condition}
\end{equation}
where $R_{\mathrm{region}}>0$ is the prescribed consensus radius.
The agents exchange state information over a time-varying undirected
communication graph
$\mathcal{G}_t=(\mathcal{V},\mathcal{E}_t)$. 
Each agent also has a sensing radius
$r_{\mathrm{sense}}$ within which it detects nearby agents,
independently of the communication graph. Sensing information and communicated state information are used for collision avoidance, whereas only communicated state information supports coordination toward consensus.
The objective is to learn distributed policies that jointly determine
a sparse time-varying communication topology and the agents' motion
control actions. The learned policies seek to drive all agents into the prescribed consensus region, reduce unnecessary communication links, and mitigate collision risk.
\subsection{Problem Formulation}\label{sec:problem-mdp}
We formulate the considered multi-agent problem as the constrained
partially observable Markov game defined in \eqref{Markov game}.
At time $t$, the global state is 
\(
s_t
=
\bigl(
s_1(t),\ldots,s_N(t),\xi_t
\bigr)\in\mathcal{S},
\)
where $s_i(t)$ is the physical state of agent $i$. Specifically, $s_i(t) = (x_i(t), v_i(t))$, where $x_i(t), v_i(t) \in \mathbb{R}^{2}$ denote the agent's position and velocity. Additionally,
$\xi_t$ is the edge set of the
time-varying communication graph
$\mathcal{G}_t$. The communication neighborhood is:
\begin{equation}
\Xi_i(t)
=
\{j\in\mathcal{I}\setminus\{i\}:(i,j)\in\xi_t\}.
\end{equation}
Thus, $\Xi_i(t)$ contains the agents whose information is directly
available to agent $i$ through active communication links. Because the global state is not directly available to individual
agents, agent $i$ receives a local observation
$o_i(t)\in\mathcal{O}_i$ and selects its actions according to
distributed policies. Its action consists of a graph-selection action
and a motion-control action as
\(
a_i(t)
=
\bigl(a_i^{g}(t),a_i^{m}(t)\bigr)
\in
\mathcal{A}_i^{g}\times\mathcal{A}_i^{m}.\)
The graph-selection action \(
a_i^{g}(t)\in\{0,1\}^{N-1}\)
contains agent $i$'s proposals for communication links with the other
agents, whereas $a_i^{m}(t)$ determines its physical motion.
The communication (graph-selection) policy is executed once every $\delta_g$ motion
steps. At a graph-update time, the agents independently propose candidate
communication links. Because these proposals may be asymmetric, they
are symmetrized to construct an undirected graph. Specifically, the
link between agents $i$ and $j$ is activated if either endpoint proposes the connection:
\begin{equation}
a_{ij}(t)
=
a_{ji}(t)
=
\max\!\left\{
a_{i,j}^{g}(t),a_{j,i}^{g}(t)
\right\},
\qquad i\neq j.
\label{eq:graph-symmetrization}
\end{equation}
The resulting edge set is
\(\xi_t=\{(i,j)\in\mathcal{I}\times\mathcal{I}:
i<j,\;a_{ij}(t)=1\}\).
This topology is held fixed between two consecutive graph updates. Let
\(
\boldsymbol{\pi}^{g}
=
\pi_1^{g}\times\cdots\times\pi_N^{g}
\) and \(
\boldsymbol{\pi}^{m}
=
\pi_1^{m}\times\cdots\times\pi_N^{m}
\)
denote the joint communication and motion policies, respectively.
The joint action $\mathbf{a}_t=(a_1(t),\ldots,a_N(t))$ induces the state transition \(s_{t+1}\sim P(\cdot\mid s_t,\mathbf{a}_t).\)
The local reward is decomposed into motion and communication
components:
\(
\mathcal{R}_i(t)
=
\mathcal{R}_i^{m}(t)+\mathcal{R}_i^{g}(t),\)
where $\mathcal{R}_i^{m}$ encourages consensus and
energy-efficient motion, while $\mathcal{R}_i^{g}$ penalizes
communication overhead and unnecessary topology variation. The
objective is to learn distributed communication and motion policies
that maximize the expected discounted team return:
\begin{equation}
\begin{aligned}
\max_{\boldsymbol{\pi}^{g},\boldsymbol{\pi}^{m}}
\quad
J_R
&=
\mathbb{E}
\left[
\sum_{t=0}^{\infty}
\gamma^t
\sum_{i=1}^{N}
\mathcal{R}_i(t)
\right]                                                     \\
\text{s.t.}\quad
J_{C_{d,i}}
&\leq
\zeta_i,
\qquad \forall i\in\mathcal{I},                             \\
J_{C_{\lambda,i}}
&\leq 0,\qquad \forall i\in\mathcal{I},
\end{aligned}
\label{eq:joint-objective}
\end{equation}
where $J_{C_{d,i}}$ and $J_{C_{\lambda,i}}$ respectively denote the expected collision-avoidance
constraint and the connectivity constraint of agent $i$ under the joint policy. Their precise definitions are provided below.

\section{Method}\label{sec:method}
We solve problem~\eqref{eq:joint-objective} using a distributed
hierarchical MADRL framework, termed DHiDRL. Each agent employs an
upper-level communication policy $\pi_i^{g}$ that selects inter-agent
links while minimizing communication overhead subject to a connectivity
constraint. Given the resulting communication graph, a lower-level
motion policy $\pi_i^{m}$ drives agents toward consensus while
satisfying the collision-avoidance constraint. The following subsections detail both levels.

\subsection{Upper-Level Communication Policy}
\label{sec:method-upper}
Each agent's upper-level policy selects time-varying communication
links using only local topology and physical-state information.
\vspace{-10pt}

\paragraph{Upper-level observation and action.}
At graph-update time $t$, agent $i$ directly observes its current
communication neighbors $\Xi_i(t)$. Each neighbor $j\in\Xi_i(t)$ sends
agent $i$ the $j$th row of its local adjacency matrix, which indicates
the active links incident to agent $j$. Using its own incident edges
and the adjacency information received from its one-hop neighbors,
agent $i$ constructs a local adjacency estimate
$\mathbf{B}^{\mathrm{loc},i}(t)$. The estimate is indexed by the complete
agent set, while all unobserved links are assigned zero. Therefore, the
corresponding estimated local graph, $\widehat{\mathcal G}_{i}(t)$, contains all agents but only a subset of the
active links in the global graph; that is, it is a spanning subgraph of
the global graph ($\widehat{\mathcal G}_{t}$). This construction uses only topology information
available through one-hop adjacency exchange and does not require
knowledge of all global links.
Accordingly, its corresponding
local Laplacian is 
\(
\widehat{L}_i(t)
=
\widehat{D}_i(t)-\mathbf{B}^{\mathrm{loc},i}(t),
\)
where $\widehat{D}_i(t)$ is the degree matrix associated with
$\mathbf{B}^{\mathrm{loc},i}(t)$. Accordingly, the upper-level observation of agent $i$ is defined as:
\begin{equation}
\begin{aligned}
o_i^{g}(t) = \Bigl[ & \mathbf{B}^{\mathrm{loc},i}(t), \; v_i(t), \; \{x_j(t)-x_i(t)\}_{j\in\Xi_i(t)}, \\
& \{v_j(t)-v_i(t)\}_{j\in\Xi_i(t)} \Bigr].
\end{aligned}
\end{equation}
Specifically, the local adjacency estimate describes the communication structure known to agent $i$. The relative positions characterize the physical separation of its active communication neighbors, while its own velocity and the relative velocities indicate how these separations and links will evolve over the $\delta_g$-step hold interval.
The upper-level action is a binary link-proposal vector:
\begin{equation}
a_i^{g}(t)
=
\bigl[a_{i1}^{g}(t),\ldots,a_{iN}^{g}(t)\bigr],
\qquad
a_{ii}^{g}(t)=0,   
\end{equation}
where
\(
a_{ij}^{g}(t)\in\{0,1\}\)
indicates whether agent $i$ proposes a communication link with agent
$j$. Because the agents make link decisions independently, their proposals are symmetrized using \eqref{eq:graph-symmetrization} and the resulting edges construct
\(
\xi_t.\)
The edge set, $\xi_t$, remains unchanged until the next update.
\vspace{-10pt}
\paragraph{Communication reward.}
For an active link, we define the communication cost as:
\begin{equation}
c_{ij}(t)
=
c_0+
\left(
\frac{\|x_i(t)-x_j(t)\|}{R_c}
\right)^{\eta},
\label{eq:communication-cost}
\end{equation}
where $c_0>0$ represents the fixed resource cost of activating a link,
$R_c$ is a reference communication distance, and $\eta>0$ controls how
rapidly the cost increases with distance. The distance-dependent term
reflects that maintaining a reliable link over a longer separation
generally requires more communication resources, such as higher
transmit power. Accordingly, the upper-level local reward is:
\begin{equation}
\mathcal{R}_i^{g}(t)
=
-\beta_b
\sum_{j\in\Xi_i(t)}
c_{ij}(t),
\label{eq:upper-reward}
\end{equation}
where $\beta_b>0$ penalizes communication-resource consumption.
Maximizing $\mathcal{R}_i^{g}$ therefore encourages sparse and
low-cost communication graphs.
\vspace{-12pt}

\paragraph{Local connectivity constraint.}
Because each agent has only a local topology estimate, it evaluates
windowed connectivity using the aggregated local Laplacian
\(
\widehat{L}_{i,H}(t)
=
\sum_{h=0}^{H-1}
\widehat{L}_i(t-h\delta_g),
\)
formed over the most recent $H$ upper-level graph decisions. The local
connectivity requirement is
\(
\lambda_2\!\left(\widehat{L}_{i,H}(t)\right)
\geq
\underline{\lambda}>0,
\)
which yields the constraint:
\begin{equation}
C_{\lambda,i}(t)
=
\max\!\left(
0,\,
\underline{\lambda}
-
\lambda_2\!\left(\widehat{L}_{i,H}(t)\right)
\right).
\label{eq:local-connectivity-cost}
\end{equation}
This constraint is zero when the prescribed local connectivity level is
satisfied and positive otherwise, providing a distributed surrogate for
network-wide information flow without requiring global topology
knowledge.
\begin{Lemma}
Suppose that each local aggregated graph
$\widehat{\mathcal G}_{i,H}(t)$ is a spanning subgraph of the global
aggregated graph $\mathcal G_H(t)$. If
\(
\lambda_2\!\left(\widehat L_{i,H}(t)\right)
\ge \underline{\lambda}>0,
\qquad \forall i,
\)
then
\(
\lambda_2\!\left(L_H(t)\right)
\ge \underline{\lambda}>0.
\)
\end{Lemma}
\begin{proof}
Because $\widehat{\mathcal G}_{i,H}(t)$ is a spanning subgraph of
$\mathcal G_H(t)$,
\(
L_H(t)=\widehat L_{i,H}(t)+L_{i,H}^{\mathrm{miss}}(t),
\)
where $L_{i,H}^{\mathrm{miss}}(t)\succeq 0$ is the Laplacian
corresponding to the global edges missing from agent $i$'s estimate.
Therefore, for every $z\in\mathbb R^N$,
\(
z^\top L_H(t)z
\ge
z^\top\widehat L_{i,H}(t)z.
\)
Let $\mathbf 1_N\in\mathbb R^N$ denote the all-ones vector. Using the
Rayleigh-quotient characterization
\[
\lambda_2(L)
=
\min_{\substack{z\neq 0\\z^\top\mathbf 1_N=0}}
\frac{z^\top Lz}{z^\top z},
\]
we obtain
\(
\lambda_2\!\left(L_H(t)\right)
\ge
\lambda_2\!\left(\widehat L_{i,H}(t)\right)
\ge
\underline{\lambda}.
\)
\end{proof}
\vspace{-10pt}

\paragraph{Distributed UUB-based optimization of the communication policy.}
Maintaining windowed connectivity is critical for preserving the information flow required for consensus. Since $C_{\lambda,i}(t)$ is computed from the aggregated local Laplacian
$\widehat{L}_{i,H}(t)$, agent $i$ can evaluate the constraint using only its local observations and one-hop topology information. We therefore develop a distributed UUB-based MADRL method for time-varying communication graphs.  For agent $i$, we define the  inadmissible connectivity set as
\(
\Delta_{\lambda,i}
=
\left\{
o_i^g:
C_{\lambda,i}^{\boldsymbol{\pi}^g}(o_i^g)
>
0
\right\},\) where $C_{\lambda,i}^{\boldsymbol{\pi}^g}$ is the expected local
connectivity constraint under the communication policy. We choose the connectivity-constraint value function:
\begin{equation}
V_{c,i}^{g}(o_i^g)
=
\mathbb{E}_{\boldsymbol{\pi}^{g}}
\left[
\sum_{\tau=0}^{\infty}
\gamma_g^{\tau}
C_{\lambda,i}(t+\tau)
\,\middle|\,
o_i^g(t)=o_i^g
\right],
\label{eq:upper-connectivity-value}
\end{equation}
as the local Lyapunov function candidate $LP_i^g$~\footnote{Following~\cite{han2021reinforcement}, we use the constraint-value function as a Lyapunov candidate. Since the comparison bounds in Eq.~(\ref{bound}) do not hold universally, we interpret the learning scheme as UUB-inspired and assess its finite-horizon reliability through post-training tests.}. Accordingly, ${\pi}_i^{g}$ is trained to
satisfy UUB condition~\eqref{uub-con} and to exhibit a negative expected variation over samples in $\Delta_{\lambda,i}$. Using an on-policy batch $\mathcal{B}_i^g$, the corresponding sampled
UUB residual is
\begin{align}
\widehat{\rho}_{\lambda,i}
&=
\frac{1}{|\mathcal{B}_i^g|}
\sum_{t\in\mathcal{B}_i^g}
\Big[
V_{c,i}^{g}(o_i^g(t+1))
\mathbf{1}_{\Delta_{\lambda,i}}(o_i^g(t+1))
\nonumber\\
&-
V_{c,i}^{g}(o_i^g(t))
\mathbf{1}_{\Delta_{\lambda,i}}(o_i^g(t))
\nonumber
+
\alpha_{3,i}^{g}
C_{\lambda,i}(t)
\mathbf{1}_{\Delta_{\lambda,i}}(o_i^g(t))
\Big].
\label{eq:sampled-connectivity-uub}
\end{align}
Enforcing $\widehat{\rho}_{\lambda,i}<0$ makes the estimated Lyapunov
value decrease, on average, when the local windowed-connectivity
constraint is violated, thereby driving the agent's local topology
estimate toward the admissible region.

To learn a communication policy that maximizes the communication reward
while enforcing the sampled UUB condition ($\widehat{\rho}_{\lambda,i}<0$), each upper-level agent
employs one actor, one reward critic $V_{r,i}^{g}$, and one
connectivity-constraint critic $V_{c,i}^{g}$. Let
$A_{r,i}^{g}(t)$ and $A_{c,i}^{g}(t)$ denote the generalized advantage
estimates associated with the communication reward
$\mathcal{R}_i^{g}(t)$ and the connectivity constraint
$C_{\lambda,i}(t)$. Both are computed from the same
on-policy trajectory using their corresponding critics
$V_{r,i}^{g}$ and $V_{c,i}^{g}$ \cite{schulman2017proximal}.
The clipped-PPO update uses the combined advantage:
\begin{equation}
\widetilde{A}_i^{g}
=
\frac{
A_{r,i}^{g}
-
\lambda_i^{g}A_{c,i}^{g}
}{
1+\lambda_i^{g}
},
\label{eq:upper-combined-advantage}
\end{equation}
where the local multiplier is updated as
\(
\lambda_i^{g}
\leftarrow
\left[
\lambda_i^{g}
+
\eta_g\widehat{\rho}_{\lambda,i}
\right]_{+}.
\)
Thus, when the sampled UUB condition is violated,
i.e., $\widehat{\rho}_{\lambda,i}>0$, $\lambda_i^g$ increases and places
greater emphasis on satisfying the connectivity constraint.
\subsection{Lower-Level Motion Policy}
\label{sec:method-lower}
Given the resulting communication graph, each lower-level policy drives its agent toward region consensus while enforcing collision avoidance.
\vspace{-10pt}

\paragraph{Lower-level observation and action.}
As discussed above, in addition to its communication neighborhood
$\Xi_i(t)$, agent $i$ has the sensing neighborhood
\(
\Xi_i^{s}(t)
=
\left\{
j\in\mathcal{I}\setminus\{i\}:
\|x_i(t)-x_j(t)\|
\leq
r_{\mathrm{sense}}
\right\}.
\)
The sensing neighborhood is independent of the communication topology:
sensing detects nearby agents for collision avoidance, whereas
communication supports consensus. Accordingly, the local motion
observation is defined as:
\begin{align} 
o_i^{m}(t) = \Bigl[&v_i(t),\, \{x_j(t)-x_i(t)\}_{j\in\Xi_i(t)\cup\Xi_i^{s}(t)},\, \nonumber \\ 
&\{v_j(t)-v_i(t)\}_{j\in\Xi_i(t)},\, \mathbf{f^c}_i(t),\, \mathbf{f^s}_i(t) \Bigr], \label{eq:motion-observation} 
\end{align}
where $\mathbf{f}_i^{c}(t),\mathbf{f}_i^{s}(t)\in\{0,1\}^{N-1}$
are communication and sensing masks, respectively. For each
$j\in\mathcal{I}\setminus\{i\}$,
\begin{equation*}
f_{ij}^{c}(t)
=
\begin{cases}
1, & j\in\Xi_i(t),\\
0, & j\notin\Xi_i(t),
\end{cases}
\qquad
f_{ij}^{s}(t)
=
\begin{cases}
1, & j\in\Xi_i^{s}(t),\\
0, & j\notin\Xi_i^{s}(t).
\end{cases}
\end{equation*}
The relative-position entry associated with agent $j$ is available when
$f_{ij}^{c}(t)=1$ or $f_{ij}^{s}(t)=1$, whereas the corresponding
relative-velocity entry is available only when $f_{ij}^{c}(t)=1$.
Unavailable entries are filled with zeros. The binary masks therefore
allow the policy to distinguish an unavailable zero-filled entry from
an actually observed relative state whose value is zero. The lower-level policy generates a bounded motion command
\(
a_i^{m}(t)
\in[-1,1]^2.
\)
The command is mapped to the agent velocity according to
\(
v_i(t)
=
v_{\max}a_i^{m}(t).
\) The agents operate in discrete time with a fixed time step $\Delta t$.
\vspace{-10pt}

\paragraph{Consensus reward.}
Let
\(
\bar{x}_i(t)
=
\frac{1}{|\Xi_i(t)|}
\sum_{j\in\Xi_i(t)}
x_j(t)
\)
denote the centroid of agent $i$'s communication neighbors when
$\Xi_i(t)\neq\emptyset$. The local region-consensus error is
\begin{equation}
e_i(t)
=
\max\!\left(
0,\,
\|x_i(t)-\bar{x}_i(t)\|-R_{\mathrm{region}}
\right),
\label{eq:local-consensus-error}
\end{equation}
where $R_{\mathrm{region}}>0$ is the target consensus radius.
The lower-level reward combines consensus progress and propulsion
energy:
\begin{equation}
\mathcal{R}_i^{m}(t)
=
w_c
\frac{
e_i(t)-e_i(t+1)
}{
v_{\max}\Delta t
}
-
w_p P_c,
\label{eq:motion-reward}
\end{equation}
where $P_c$ is propulsion cost and $w_c,w_p>0$ are weight the consensus progress and propulsion cost, 
respectively.

\vspace{-10pt}

\paragraph{Velocity-aware collision-avoidance constraint.}
Let the closest sensed neighbor of agent $i$ be
\(
j_i^{*}(t)
=
\arg\min_{j\in\Xi_i^{s}(t)}
\|x_i(t)-x_j(t)\|,
\)
and define the current minimum sensed-neighbor distance as
\(
g_i(t)
=
\|x_i(t)-x_{j_i^{*}}(t)\|.
\)
When $\Xi_i^{s}(t)=\emptyset$, we set $g_i(t)$ to a sufficiently large
value so that no collision cost is incurred. A distance-only constraint may react too late when two agents approach
each other rapidly. We therefore compute the nonnegative closing speed:
\begin{equation}
\dot{g}_i^{-}(t)
=
\max\!\left(
0,\,
-\frac{
\bigl(x_i(t)-x_{j_i^{*}}(t)\bigr)^{\top}
\bigl(v_i(t)-v_{j_i^{*}}(t)\bigr)}
{\max\{g_i(t),\varepsilon_g\}}
\right),
\label{eq:closing-speed}
\end{equation}
where $\varepsilon_g>0$ is a small distance regularization constant preventing division by zero, and define the predicted separation as
\(
\widehat{g}_i(t)
=
g_i(t)
-
k\dot{g}_i^{-}(t)\Delta t,
\)
where $k\geq0$ is the look-ahead coefficient. The velocity-aware collision-avoidance constraint function is:
\begin{equation}
\mathcal{C}_{d,i}(t)
=
\left(
\frac{d_{\mathrm{safe}}}
{\max\{\widehat{g}_i(t),d_{\mathrm{floor}}\}}
\right)^{2},
\qquad d_{\mathrm{floor}}>0,
\label{eq:safety-cost}
\end{equation}
where $d_{\mathrm{floor}}=0.2d_{\mathrm{safe}}$ bounds the collision-risk cost, $d_{\mathrm{safe}}$ is the required separation. Because
\eqref{eq:safety-cost} is evaluated using the sensing neighborhood, collision avoidance remains active even when two nearby agents are not
connected through the learned communication graph.
\vspace{-10pt}

\begin{table*}[t]
\centering
\caption{Consensus, communication, and safety performance (nominal operation). Cons.: consensus rate (mean $\pm$ s.d.\ over five seeds); $T_c$: consensus time (s); $R_l$: link usage (\%); $B$: communication cost per second; $B^{c}_{\mathrm{tot}}$: total communication cost per successful consensus task; $V_r$: violation rate (time-averaged number of agents closer than $d_{\mathrm{safe}}$ to another).}
\label{tab:main}
\renewcommand{\arraystretch}{1.05}
\setlength{\tabcolsep}{2.6pt}
\footnotesize
\begin{tabular}{c l | c c c c c c | c c c c c c}
\hline
 & & \multicolumn{6}{c|}{Robotarium} & \multicolumn{6}{c}{Quadrotor} \\
$N$ & Method & Cons.\ (\%) & $T_c$ & $R_l$ & $B$ & $B^{c}_{\mathrm{tot}}$ & $V_r$ & Cons.\ (\%) & $T_c$ & $R_l$ & $B$ & $B^{c}_{\mathrm{tot}}$ & $V_r$ \\
\hline
 \multirow{4}{*}{4} & DHiDRL & 77.6$\pm$25.0 & 17.8 & 50 & 1.45 & 26.2 & 0.046 & 99.1$\pm$0.8 & 6.8 & 60 & 1.01 & 6.9 & 0.053 \\
  & FC & 100.0$\pm$0.0 & 9.6 & 100 & 3.65 & 39.0 & 0.044 & 99.9$\pm$0.1 & 5.4 & 100 & 1.82 & 10.3 & 0.051 \\
  & CPPO & 100.0$\pm$0.0 & 9.8 & 100 & 3.63 & 39.5 & 0.051 & 100.0$\pm$0.0 & 4.5 & 100 & 1.94 & 9.2 & 0.076 \\
  & SOFT & 66.8$\pm$42.2 & 15.3 & 44 & 1.22 & 22.0 & 0.040 & 83.2$\pm$21.9 & 9.0 & 45 & 0.65 & 5.5 & 0.072 \\
\hline
 \multirow{4}{*}{6} & DHiDRL & 99.7$\pm$0.4 & 17.7 & 55 & 4.27 & 76.0 & 0.150 & 90.6$\pm$13.7 & 12.7 & 57 & 1.92 & 23.1 & 0.127 \\
  & FC & 100.0$\pm$0.0 & 12.4 & 100 & 8.42 & 109.8 & 0.195 & 99.9$\pm$0.2 & 6.9 & 100 & 4.19 & 29.7 & 0.174 \\
  & CPPO & 100.0$\pm$0.0 & 12.4 & 100 & 8.41 & 109.4 & 0.196 & 99.9$\pm$0.1 & 5.7 & 100 & 4.45 & 26.0 & 0.232 \\
  & SOFT & 59.5$\pm$37.0 & 21.2 & 34 & 2.10 & 51.1 & 0.136 & 97.7$\pm$0.5 & 10.9 & 42 & 1.39 & 14.8 & 0.111 \\
\hline
 \multirow{5}{*}{8} & DHiDRL & 92.7$\pm$15.0 & 17.9 & 53 & 7.24 & 132.6 & 0.290 & 82.2$\pm$22.3 & 10.9 & 48 & 2.97 & 31.1 & 0.271 \\
  & FC & 100.0$\pm$0.0 & 13.4 & 100 & 15.20 & 209.5 & 0.456 & 99.9$\pm$0.1 & 5.4 & 100 & 8.31 & 44.9 & 0.447 \\
  & CPPO & 100.0$\pm$0.0 & 13.6 & 100 & 15.23 & 212.5 & 0.381 & 100.0$\pm$0.0 & 5.4 & 100 & 8.27 & 45.2 & 0.321 \\
  & SOFT & 79.8$\pm$23.2 & 20.1 & 42 & 5.00 & 107.1 & 0.295 & 53.1$\pm$34.2 & 12.9 & 45 & 2.37 & 32.0 & 0.198 \\
  & Expo-CPPO$^{\dagger}$ & 83.5$\pm$7.9 & 25.2 & 24 & 3.10 & 79.9 & 0.371 & 93.6$\pm$5.0 & 13.1 & 24 & 1.47 & 18.5 & 0.426 \\
\hline
 \multirow{5}{*}{16} & DHiDRL & 87.7$\pm$10.2 & 23.3 & 62 & 32.98 & 780.4 & 1.571 &  &  &  &  &  &  \\
  & FC & 91.7$\pm$18.5 & 16.3 & 100 & 58.22 & 978.4 & 2.008 &  &  &  &  &  &  \\
  & CPPO & 2.2$\pm$2.2 & -- & 100 & 46.71 & -- & 1.204 &  &  &  &  &  &  \\
  & SOFT & 79.1$\pm$11.1 & 28.0 & 65 & 32.72 & 946.4 & 1.581 &  &  &  &  &  &  \\
  & Expo-CPPO$^{\dagger}$ & 0.4$\pm$0.3 & -- & 12 & 6.03 & -- & 1.263 &  &  &  &  &  &  \\
\hline
\end{tabular}
\end{table*}

\paragraph{UUB-based motion-policy optimization.}
For agent $i$, define the unsafe collision-risk set as 
\(
\Delta_{d,i}
=
\left\{
o_i^m:
C_{d,i}^{\boldsymbol{\pi}^m}(o_i^m)\geq\zeta_{d,i}
\right\},
\)
where $\zeta_{d,i}$ is the admissible collision-risk threshold. The
collision-constraint value function is:
\begin{equation}
V_{c,i}^{m}(o_i^m)
=
\mathbb{E}_{\boldsymbol{\pi}^{m}}
\left[
\sum_{\tau=0}^{\infty}
\gamma_m^{\tau} C_{d,i}(t+\tau)
\,\middle|\,
o_i^m(t)=o_i^m
\right],
\label{eq:safety-value}
\end{equation}
and is chosen as the local Lyapunov function candidate. Each agent employs one motion actor, one reward critic $V_{r,i}^{m}$,
and one collision-constraint critic $V_{c,i}^{m}$. Let
$A_{r,i}^{m}(t)$ and $A_{c,i}^{m}(t)$ denote the generalized advantage
estimates associated with the motion reward and collision constraint,
respectively, computed from the same on-policy rollout. The clipped-PPO
update uses:
\(\widetilde{A}_i^{m}
=
\frac{
A_{r,i}^{m}
-
\lambda_i^{m}A_{c,i}^{m}
}{
1+\lambda_i^{m}
},\)
where $\lambda_i^{m}\geq0$ balances reward maximization and collision
avoidance. The normalization by $1+\lambda_i^{m}$ prevents the
policy-update magnitude from growing excessively as the multiplier
increases. Using $V_{c,i}^{m}$ as the Lyapunov candidate, $\lambda_i^{m}$ is
updated by projected dual ascent, following the same decrease procedure of sampled UUB
condition used for the upper-level policy. Thus, larger violations increase the emphasis placed on
collision avoidance. Unlike the upper-level policy, which operates over a time-varying and
partially observed communication graph, the motion policy adopts the
fully connected UUB-based MADRL, because each agent senses all nearby
agents required to evaluate its collision-avoidance constraint.
\section{Experiments}
\subsection{Evaluation Protocol}
We use the Robotarium (GRITSBots; $R_{\mathrm{region}}=1$~m, $d_{\mathrm{safe}}=0.15$~m, horizon
49.5~s) and a quadrotor environment (Crazyflie CF2X in gym-pybullet-drones; $R_{\mathrm{region}}=7$~m,
$d_{\mathrm{safe}}=1.4$~m, horizon 50~s). We compare DHiDRL with four baselines.
\emph{FC}~\cite{termehchi2024distributed} uses a fully connected graph and retains the UUB-based
collision avoidance. \emph{CPPO}~\cite{ray2019benchmarking} also uses a fully connected graph but
enforces an expected collision-cost budget with a Lagrange multiplier.
\emph{SOFT}~\cite{batra2022decentralized} keeps DHiDRL's hierarchy and learned communication but
replaces the constraints with fixed reward penalties. \emph{Expo-CPPO}, inspired by
ExpoComm~\cite{li2025exponential}, replaces the learned communication with a fixed one-peer
exponential schedule (at update $k$, agent $i$ links bidirectionally to $(i+2^{\,k \bmod m}) \bmod N$,
$m=\lceil\log_2 N\rceil$) and trains motion as in CPPO; it uses at most two links per agent but cannot
adapt to positions or link failures and does not enforce windowed connectivity.
Each method is trained with five seeds, and each frozen policy is evaluated on the same 300 test
episodes. An episode ends at the consensus time $T_c$, when
$\max_i\lVert x_i-\bar x\rVert\le 1.2R_{\mathrm{region}}$ (20\% tolerance on the training target), or
at the horizon. We report the consensus rate, $T_c$, link usage $R_l$, cost per second $B$
(Eq.~(10)), total cost per successful task
$B^{c}_{\mathrm{tot}}=\sum_{t<T_c}\sum_{(i,j)\in\mathcal{E}_t}c_{ij}(t)\Delta t$, and violation rate
$V_r$ (time-averaged number of agents within $d_{\mathrm{safe}}$ of another). An episode satisfies
consensus (C) if $T_c$ is reached, connectivity (K) if $\lambda_2\ge\lambda_H$ at every assessed step
until $T_c$, and safety (S) if no pair is closer than $d_{\mathrm{safe}}$ until $T_c$. For a model with
$s$ successes in $M=300$ episodes, the exact one-sided 95\% Clopper--Pearson lower bound
$p_L=\mathrm{Beta}^{-1}(0.05;s,M-s+1)$ ($p_L=0$ if $s=0$; at most $0.990$) bounds the success
probability of a new episode with 95\% confidence. We report the minimum $p_L$ over the five seeds, a
95\% lower bound for the worst, and hence every, trained model. In the outage scenario, each link
fails with probability 0.3 for 5~s (15--20~s). Recovery from the outage
is assessed on the full-length trajectories with a restoration-or-maintenance criterion: windowed connectivity must hold
throughout the episode, except within 5 s after the end of the outage.
\begin{table}[t]
\centering
\caption{Worst-seed 95\% lower bounds $p_L$ on the probability of reaching consensus (C), maintaining windowed connectivity (K), and remaining safe (S) until consensus (nominal operation).}
\label{tab:rel}
\renewcommand{\arraystretch}{1.05}
\setlength{\tabcolsep}{3.2pt}
\footnotesize
\begin{tabular}{c l | c c c | c c c}
\hline
 & & \multicolumn{3}{c|}{Robotarium} & \multicolumn{3}{c}{Quadrotor} \\
$N$ & Method & $p_L^{\mathrm{C}}$ & $p_L^{\mathrm{K}}$ & $p_L^{\mathrm{S}}$ & $p_L^{\mathrm{C}}$ & $p_L^{\mathrm{K}}$ & $p_L^{\mathrm{S}}$ \\
\hline
 \multirow{4}{*}{4} & DHiDRL & 0.37 & 0.96 & 0.61 & 0.96 & 0.95 & 0.59 \\
  & FC & 0.99 & 0.99 & 0.78 & 0.98 & 0.99 & 0.63 \\
  & CPPO & 0.99 & 0.99 & 0.76 & 0.99 & 0.99 & 0.59 \\
  & SOFT & 0.02 & 0.00 & 0.68 & 0.44 & 0.90 & 0.31 \\
\hline
 \multirow{4}{*}{6} & DHiDRL & 0.97 & 0.94 & 0.39 & 0.62 & 0.70 & 0.26 \\
  & FC & 0.99 & 0.99 & 0.44 & 0.98 & 0.99 & 0.28 \\
  & CPPO & 0.99 & 0.99 & 0.46 & 0.98 & 0.99 & 0.24 \\
  & SOFT & 0.01 & 0.00 & 0.38 & 0.95 & 0.10 & 0.23 \\
\hline
 \multirow{5}{*}{8} & DHiDRL & 0.61 & 0.82 & 0.14 & 0.44 & 0.41 & 0.05 \\
  & FC & 0.99 & 0.99 & 0.16 & 0.98 & 0.99 & 0.07 \\
  & CPPO & 0.99 & 0.99 & 0.18 & 0.99 & 0.99 & 0.10 \\
  & SOFT & 0.34 & 0.00 & 0.09 & 0.05 & 0.02 & 0.03 \\
  & Expo-CPPO$^{\dagger}$ & 0.69 & 0.00 & 0.07 & 0.84 & 0.00 & 0.00 \\
\hline
 \multirow{5}{*}{16} & DHiDRL & 0.70 & 0.81 & 0.00 &  &  &  \\
  & FC & 0.54 & 0.99 & 0.00 &  &  &  \\
  & CPPO & 0.00 & 0.99 & 0.00 &  &  &  \\
  & SOFT & 0.59 & 0.84 & 0.00 &  &  &  \\
  & Expo-CPPO$^{\dagger}$ & 0.00 & 0.00 & 0.00 &  &  &  \\
\hline
\end{tabular}
\end{table}
\section{Results and Analysis}

\subsection{Consensus, Communication, and Safety Performance}
DHiDRL activates only 48--62\% of the links and lowers the cost per second by 45--64\% relative to
FC (Table~\ref{tab:main}), while reaching consensus in 99.7\% and 92.7\% of Robotarium episodes at
$N=6,8$ and in 99.1\% and 90.6\% of quadrotor episodes at $N=4,6$. Among the communication-limited
methods, it reaches consensus more often than SOFT in six of seven settings and more often than
Expo-CPPO in the Robotarium (92.7\% vs.\ 83.5\%). Sparse communication does not compromise safety:
the violation rate $V_r$ of DHiDRL is lower than that of FC and CPPO at $N=6,8$ in both environments
(e.g., 0.29 vs.\ 0.38--0.46 at Robotarium $N=8$), comparable at $N=4$, and below that of Expo-CPPO.
The price of distributed decisions on sparse communication is slower convergence
(1.3--2.2$\times$ the $T_c$ of FC) and a lower consensus rate than FC and CPPO at Robotarium $N=4$
and quadrotor $N=8$. This gap is driven by individual seeds: at Robotarium $N=8$, four of five DHiDRL
models reach consensus in at least 98.7\% of episodes, and one in 66\%. The connectivity threshold
$\lambda_H$ controls this trade-off: since the convergence rate of consensus dynamics increases with
the algebraic connectivity of the communication graph, a larger $\lambda_H$ is expected to yield faster
and more reliable consensus at the cost of more active links and hence a smaller communication saving.
All results use $\lambda_H=0.25$; a systematic study of this trade-off is left for future work.
\subsection{Total Communication Cost}
Because DHiDRL converges more slowly, its lower rate $B$ does not translate one-to-one into a lower
total cost. Per successful task, it still requires 31--37\% less communication than FC in the
Robotarium and 22--33\% less in the quadrotor environment ($N\le8$), and 34--43\% less over a fixed
horizon. Including the cost of episodes without consensus, the saving is 28--31\% where DHiDRL
converges reliably and about zero ($\pm6\%$) elsewhere ({Appendix~C}). SOFT and Expo-CPPO
communicate less in total, but only by giving up connectivity.

\subsection{Connectivity and Safety Reliability}
\emph{Connectivity} is where DHiDRL differs most from the other communication-limited methods
(Table~\ref{tab:rel}): its worst-seed bound is 0.82--0.96 (Robotarium) and 0.42--0.95 (quadrotor),
whereas that of SOFT falls to 0.00--0.10 for $N=6,8$, and that of Expo-CPPO is 0, since a fixed
one-peer schedule cannot meet the windowed $\lambda_2$ criterion. FC and CPPO meet it by keeping all
links active. \emph{Safety} is the most restrictive requirement for every method. At $N=6$, the safety
bounds of DHiDRL are close to those of FC and CPPO (0.39 vs.\ 0.44--0.46 and 0.26 vs.\ 0.24--0.28),
and somewhat lower at $N=8$, because its longer episodes give more opportunities for a violation.
Quadrotor violations are mostly intrusions into the margin: 97.7\%, 94.4\%, and 85.5\% of DHiDRL
episodes are contact-free until consensus ($N=4,6,8$), close to FC and CPPO (98.4\%, 93.9--95.3\%,
88.9--91.3\%). In the Robotarium, contact-level approaches are common for all methods
(Appendix~C), so every learned policy would require a safety filter on hardware.

\subsection{Communication-Outage Robustness}
Under the outage, the consensus rate of every method changes by at most 2.6 percentage points, since
agents sense nearby positions without communication. Evaluated on full-length trajectories, DHiDRL
restored windowed connectivity within 5~s after the outage in 100\% of Robotarium episodes for every
$N$ (worst-seed $p_L=0.99$ for $N\le8$) and in 100\%, 100\%, and 99.7\% of quadrotor episodes
($N=4,6,8$). SOFT restored it in about half of the Robotarium episodes at $N=4,6$ and in 80.5\% and
74.3\% of quadrotor episodes at $N=6,8$; Expo-CPPO never meets the criterion, and FC and CPPO keep all
links active ({Appendix~C}).

\subsection{Scalability}
With $N=16$ robots, DHiDRL reaches consensus in 87.7\% of episodes, close to FC (91.7\%) and above SOFT
(79.1\%), CPPO (2.2\%), and Expo-CPPO (0.4\%); its worst-seed consensus bound (0.71) is the highest of
all methods, and it maintains connectivity ($p_L=0.82$) at a 20\% lower total cost per task than FC.
Safety, however, is not achieved by \emph{any} method: about half of the time steps contain a
violation. Episodes start safe, and the first violation occurs after a median of about 5~s, during
convergence; we attribute this to the training safety cost, which considers only the nearest sensed
neighbour. In the quadrotor environment with $N=16$, the constrained policies (CPPO, SOFT, DHiDRL) did
not learn to reach consensus (at most 2.9\%, vs.\ 96.7\% for FC), so we do not compare methods at this
size. A multi-neighbour safety cost and a safety filter are left for future work.
\section{Conclusion}
This paper proposed DHiDRL, a distributed hierarchical MADRL framework
for safe and communication-efficient region consensus. Its upper-level policy learns sparse, time-varying communication links under a windowed
connectivity constraint, while its lower-level policy controls agent motion subject to collision-avoidance constraints. The proposed local connectivity condition was shown to imply the corresponding global
connectivity bound. Results on quadrotor and Robotarium tasks show that DHiDRL reduces total communication relative to full communication, maintains and restores windowed connectivity, and lowers the safety-violation rate for larger teams, at the cost of slower convergence. %

\bibliographystyle{aaai}
\bibliography{references}

\begin{thebibliography}{}

\bibitem[\protect\citeauthoryear{Achiam \bgroup et al\mbox.\egroup
  }{2017}]{achiam2017constrained}
Achiam, J.; Held, D.; Tamar, A.; and Abbeel, P.
\newblock 2017.
\newblock Constrained policy optimization.
\newblock In {\em Proceedings of the 34th International Conference on Machine
  Learning},  22--31.

\bibitem[\protect\citeauthoryear{Batra \bgroup et al\mbox.\egroup
  }{2022}]{batra2022decentralized}
Batra, S.; Huang, Z.; Petrenko, A.; Kumar, T.; Molchanov, A.; and Sukhatme,
  G.~S.
\newblock 2022.
\newblock Decentralized control of quadrotor swarms with end-to-end deep
  reinforcement learning.
\newblock In {\em Conference on robot learning},  576--586.
\newblock PMLR.

\bibitem[\protect\citeauthoryear{Berner \bgroup et al\mbox.\egroup
  }{2019}]{berner2019dota}
Berner, C.; Brockman, G.; Chan, B.; Cheung, V.; Dennison, C.; Farhi, D.;
  Fischer, Q.; Hashme, S.; Hesse, C.; J{\'o}zefowicz, R.; et~al.
\newblock 2019.
\newblock Dota 2 with large scale deep reinforcement learning.
\newblock {\em arXiv preprint arXiv:1912.06680}.

\bibitem[\protect\citeauthoryear{Gu \bgroup et al\mbox.\egroup
  }{2023}]{gu2023safe}
Gu, S.; Kuba, J.~G.; Chen, Y.; Du, Y.; Yang, L.; Knoll, A.; and Yang, Y.
\newblock 2023.
\newblock Safe multi-agent reinforcement learning for multi-robot control.
\newblock {\em Artificial Intelligence} 319:103905.

\bibitem[\protect\citeauthoryear{Gu \bgroup et al\mbox.\egroup
  }{2024}]{gu2024review}
Gu, S.; Yang, L.; Du, Y.; Chen, G.; Walter, F.; Wang, J.; and Knoll, A.
\newblock 2024.
\newblock A review of safe reinforcement learning: Methods, theories, and
  applications.
\newblock {\em IEEE Transactions on Pattern Analysis and Machine Intelligence}
  46(12):11216--11235.

\bibitem[\protect\citeauthoryear{Han \bgroup et al\mbox.\egroup
  }{2021}]{han2021reinforcement}
Han, M.; Tian, Y.; Zhang, L.; Wang, J.; and Pan, W.
\newblock 2021.
\newblock Reinforcement learning control of constrained dynamic systems with
  uniformly ultimate boundedness stability guarantee.
\newblock {\em Automatica} 129:109689.

\bibitem[\protect\citeauthoryear{Li \bgroup et al\mbox.\egroup
  }{2025a}]{li2025efficient}
Li, D.; Lou, N.; Xu, Z.; Zhang, B.; and Fan, G.
\newblock 2025a.
\newblock Efficient communication in multi-agent reinforcement learning with
  implicit consensus generation.
\newblock In {\em Proceedings of the AAAI Conference on Artificial
  Intelligence}, volume~39,  23240--23248.

\bibitem[\protect\citeauthoryear{Li \bgroup et al\mbox.\egroup
  }{2025b}]{li2025exponential}
Li, X.; Wang, X.; Bai, C.; and Zhang, J.
\newblock 2025b.
\newblock Exponential topology-enabled scalable communication in multi-agent
  reinforcement learning.
\newblock In {\em International Conference on Learning Representations}, volume
  2025,  20686--20706.

\bibitem[\protect\citeauthoryear{Lowe \bgroup et al\mbox.\egroup
  }{2017}]{lowe2017multi}
Lowe, R.; Wu, Y.~I.; Tamar, A.; Harb, J.; Pieter~Abbeel, O.; and Mordatch, I.
\newblock 2017.
\newblock Multi-agent actor-critic for mixed cooperative-competitive
  environments.
\newblock {\em Advances in neural information processing systems} 30.

\bibitem[\protect\citeauthoryear{Meng and Tan}{2024}]{meng2024pmac}
Meng, X., and Tan, Y.
\newblock 2024.
\newblock {PMAC}: Personalized multi-agent communication.
\newblock In {\em Proceedings of the AAAI Conference on Artificial
  Intelligence}, volume~38,  17505--17513.

\bibitem[\protect\citeauthoryear{Orr and Dutta}{2023}]{orr2023multi}
Orr, J., and Dutta, A.
\newblock 2023.
\newblock Multi-agent deep reinforcement learning for multi-robot applications:
  A survey.
\newblock {\em Sensors} 23(7):3625.

\bibitem[\protect\citeauthoryear{Oubbati \bgroup et al\mbox.\egroup
  }{2021}]{oubbati2021dispatch}
Oubbati, O.~S.; Atiquzzaman, M.; Baz, A.; Alhakami, H.; and Ben-Othman, J.
\newblock 2021.
\newblock Dispatch of uavs for urban vehicular networks: A deep reinforcement
  learning approach.
\newblock {\em IEEE Transactions on Vehicular Technology} 70(12):13174--13189.

\bibitem[\protect\citeauthoryear{Rashid \bgroup et al\mbox.\egroup
  }{2020}]{rashid2020monotonic}
Rashid, T.; Samvelyan, M.; De~Witt, C.~S.; Farquhar, G.; Foerster, J.; and
  Whiteson, S.
\newblock 2020.
\newblock Monotonic value function factorisation for deep multi-agent
  reinforcement learning.
\newblock {\em Journal of Machine Learning Research} 21(178):1--51.

\bibitem[\protect\citeauthoryear{Ray, Achiam, and
  Amodei}{2019}]{ray2019benchmarking}
Ray, A.; Achiam, J.; and Amodei, D.
\newblock 2019.
\newblock Benchmarking safe exploration in deep reinforcement learning.
\newblock {\em arXiv preprint arXiv:1910.01708} 7(1):2.

\bibitem[\protect\citeauthoryear{Ren and Beard}{2008}]{ren2008distributed}
Ren, W., and Beard, R.~W.
\newblock 2008.
\newblock {\em Distributed consensus in multi-vehicle cooperative control:
  Theory and applications}.
\newblock Springer.

\bibitem[\protect\citeauthoryear{Schulman \bgroup et al\mbox.\egroup
  }{2017}]{schulman2017proximal}
Schulman, J.; Wolski, F.; Dhariwal, P.; Radford, A.; and Klimov, O.
\newblock 2017.
\newblock Proximal policy optimization algorithms.
\newblock {\em arXiv preprint arXiv:1707.06347}.

\bibitem[\protect\citeauthoryear{Termehchi \bgroup et al\mbox.\egroup
  }{2024}]{termehchi2024distributed}
Termehchi, A.; Syed, A.; Kennedy, W.~S.; and Erol-Kantarci, M.
\newblock 2024.
\newblock Distributed safe multi-agent reinforcement learning: Joint design of
  thz-enabled uav trajectory and channel allocation.
\newblock {\em IEEE Transactions on Vehicular Technology} 73(10):14172--14186.

\bibitem[\protect\citeauthoryear{Usmanova \bgroup et al\mbox.\egroup
  }{2024}]{usmanova2024log}
Usmanova, I.; As, Y.; Kamgarpour, M.; and Krause, A.
\newblock 2024.
\newblock Log barriers for safe black-box optimization with application to safe
  reinforcement learning.
\newblock {\em Journal of Machine Learning Research} 25(171):1--54.

\bibitem[\protect\citeauthoryear{Wu \bgroup et al\mbox.\egroup
  }{2020}]{wu2020multi}
Wu, T.; Zhou, P.; Liu, K.; Yuan, Y.; Wang, X.; Huang, H.; and Wu, D.~O.
\newblock 2020.
\newblock Multi-agent deep reinforcement learning for urban traffic light
  control in vehicular networks.
\newblock {\em IEEE Transactions on Vehicular Technology} 69(8):8243--8256.

\bibitem[\protect\citeauthoryear{Yu \bgroup et al\mbox.\egroup
  }{2022}]{yu2022surprising}
Yu, C.; Velu, A.; Vinitsky, E.; Gao, J.; Wang, Y.; Bayen, A.; and Wu, Y.
\newblock 2022.
\newblock The surprising effectiveness of ppo in cooperative multi-agent games.
\newblock {\em Advances in neural information processing systems}
  35:24611--24624.

\end{thebibliography}

\clearpage
\appendix
\setcounter{secnumdepth}{2}

\clearpage
\section{Training Algorithm}

Algorithm~\ref{alg:main} shows the complete training algorithm for DHiDRL. The communication policy is updated every $\delta_g$ control steps, while the motion policy is updated at every control step. Both policies are trained using PPO with separate reward and constraint critics. The motion policy enforces collision avoidance, while the communication policy enforces the windowed connectivity constraint.

\begin{algorithm}[t]
\caption{Training Algorithm of DHiDRL}
\label{alg:main}
\SetKwInOut{Input}{Input}
\SetKwInOut{Output}{Output}

\Input{Rollout length $T$, mini-batch size $M$, graph interval $\delta_g$,
training updates $U$}

Initialize per-agent policies
$\{\pi^{g}_{\theta^{i}_g},\pi^{m}_{\theta^{i}_m}\}_{i=1}^{N}$,
critics $\{V^{m}_{r,i},V^{m}_{c,i},V^{g}_{r,i},V^{g}_{c,i}\}$,
$\lambda^{g}_i,\lambda^{m}_i$,
$\mathcal{B}\leftarrow\emptyset$\;

\For{$update=1$ \KwTo $U$}{

    \For{$t=1$ \KwTo $T$}{

        Observe $o^{g}_{i,t},o^{m}_{i,t}$\;

        \If{$(t-1) ~\% ~\delta_g=0$}{
            $a^{g}_{i,t}\sim
            \pi^{g}_{\theta^{i}_g}(\cdot|o^{g}_{i,t})$\;
            $\xi_t\leftarrow
            \mathrm{sym}(a^{g}_{1,t},\ldots,a^{g}_{N,t})$\;
        }

        $u_{i,t}\sim
        \pi^{m}_{\theta^{i}_m}(\cdot|o^{m}_{i,t})$\;

        Execute $(\xi_t,u_{i,t})$\;

        Obtain $\mathcal{R}_{i,t},\mathcal{R}^{g}_{i,t},
        \mathcal{C}_{i,t},o^{g}_{i,t+1},o^{m}_{i,t+1}$\;

        Store $(o^{g}_{i,t},a^{g}_{i,t},o^{m}_{i,t},u_{i,t},
        \mathcal{R}_{i,t},\mathcal{R}^{g}_{i,t},\mathcal{C}_{i,t},
        o^{g}_{i,t+1},o^{m}_{i,t+1})$ in $\mathcal{B}$\;

        \If{terminated \textbf{or} truncated}{
            Reset environment\;
        }
    }

    Compute $\hat{A}^{m}_{r},\hat{A}^{m}_{c}, \hat{A}^{g}_{r},\hat{A}^{g}_{c}$ using GAE\;

    \For{each epoch}{
        \For{each mini-batch $\mathcal{M}\subset\mathcal{B}$}{

            Update $\theta^{i}_m$ using
            $\mathcal{L}^{m}_{\mathrm{PPO}}
            (\theta^{i}_m,\lambda^{m}_i)$\;

            Update $\theta^{i}_g$ using
            $\mathcal{L}^{g}_{\mathrm{PPO}}
            (\theta^{i}_g,\lambda^{g}_i)$\;

            Update $V^{m}_{r,i},V^{m}_{c,i},
            V^{g}_{r,i},V^{g}_{c,i}$ using $\mathcal{L}_{V}$\;
        }
    }

    Update $\lambda_i^m$ using the sampled UUB decrease residual and
    $\lambda_i^g$ using the connectivity violation\;

    $\mathcal{B}\leftarrow\emptyset$\;
}

\Output{$\{\pi^{g}_{\theta^{i}_g},
\pi^{m}_{\theta^{i}_m}\}_{i=1}^{N}$}
\end{algorithm}

\section{Implementation Details}

\subsection{Network Architectures}

Each agent maintains independent actor and critic networks without parameter sharing. All networks are implemented as multilayer perceptrons with three hidden layers of 512 units and \texttt{tanh} activations. The lower-level PPO actor parameterizes a diagonal Gaussian policy over the continuous motion command, with the log standard deviation initialized to $-1$. During training, actions are sampled from the policy distribution, whereas deterministic evaluation executes the mean action. The upper-level PPO actor parameterizes independent Bernoulli distributions over the candidate communication links. Each agent maintains four critics, namely the lower-level reward and constraint critics ($V_r^m$, $V_c^m$) and the upper-level reward and constraint critics ($V_r^g$, $V_c^g$), all using the same network architecture. All actors and critics receive only the local observations defined in the main paper.

\subsection{Hyperparameters}

Table~\ref{tab:hyper} shows the training hyperparameters used for
all methods and benchmarks unless otherwise specified.

\begin{table}[t]
\centering
\small
\begin{tabular}{@{}lcr@{}}
\toprule
Parameter & Symbol & Value \\
\midrule
\multicolumn{3}{@{}l}{\emph{PPO optimization}}\\
Learning rate (both levels)   & $\alpha$ & $1.5\times10^{-4}$ \\
Clip ratio                    & $\epsilon$ & $0.1$ \\
Rollout length                & $T$ & $1024$ \\
Mini-batch size               & $M$ & $1024$ \\
Epochs                        & -- & $5$ \\
Motion discount factor        & $\gamma_m$ & $0.995$ \\
Communication discount factor & $\gamma_g$ & $0.99$ \\
Motion constraint-critic discount & -- & $0.995$ \\
Comm. constraint-critic discount  & -- & $0.99$ \\
Lyapunov-network discount     & $\gamma_{\mathrm{stab}}$ & $0.90$ \\
Lyapunov target smoothing     & $\tau$ & $0.005$ \\
Lyapunov loss coefficient     & -- & $2.0$ \\
GAE parameter                 & $\lambda_{\mathrm{GAE}}$ & $0.95$ \\
Entropy coefficient           & -- & $10^{-3}$ \\
Value loss coefficient        & -- & $0.5$ \\
Gradient clipping             & -- & $0.5$ \\
Hidden units / layers / activation & -- & $512$ / $3$ / tanh \\
Training updates              & $U$ & $1300$ \\
\midrule
\multicolumn{3}{@{}l}{\emph{Constraints}}\\
Connectivity threshold        & $\underline{\lambda}$ & $0.25$ \\
Window length                 & $H$ & $2$ \\
Graph update interval         & $\delta_g$ & $5$ \\
Unsafe-set threshold          & $\zeta_d$ & $1.0$ \\
Velocity look-ahead           & $k$ & $3$ \\
UUB decrease coeff.\ (motion) & $\alpha_3^m$ & $0.3$ \\
UUB decrease coeff.\ (comm.)  & $\alpha_3^g$ & $1.0$ \\
Motion dual step size         & $\eta_m$ & $0.02$ \\
Communication dual step size  & $\eta_g$ & $0.02$ \\
\midrule
\multicolumn{3}{@{}l}{\emph{Rewards}}\\
Consensus weight              & $w_c$ & $5.0$ \\
Propulsion weight             & $w_p$ & $0.2$ \\
Budget weight         & $\beta_b$ & $0.9$ \\
Base link cost                & $c_0$ & $0.05$ \\
Path-loss exponent            & $\eta$ & $2.0$ \\
\bottomrule
\end{tabular}
\caption{Training hyperparameters.}
\label{tab:hyper}
\end{table}

\subsection{Environment and Evaluation Settings}

Table~\ref{tab:env} lists the benchmark settings used in all experiments. The quadrotor benchmark
uses Gym-PyBullet-Drones (CF2X model with PyBullet physics at 240\,Hz), whereas the Robotarium
benchmark uses the official Robotarium simulator with GRITSBot differential-drive dynamics. Spawn
positions are sampled uniformly within the arena. During training, initial configurations are
sampled from a prioritized replay pool containing 128 spawn seeds with replay probability 0.5. Each
method is trained with five independent seeds. Each trained policy is evaluated deterministically
(mean action) on 300 test episodes whose initial positions and link-failure realizations are
generated from a fixed test seed separate from the training pool; all methods are evaluated on the
same test episodes. Reported results are means $\pm$ standard deviations over the five training
runs, and reliability bounds are the minimum over the five runs.

\begin{table}[t]
\centering
\small
\begin{tabular}{@{}lrr@{}}
\toprule
Parameter & Quadrotor & Robotarium \\
\midrule
Time step $\Delta t$ [s]             & $0.05$  & $0.099$ \\
Episode length [steps]                      & $1000$  & $500$ \\
Safety distance $d_{\mathrm{safe}}$ [m]     & $1.4$   & $0.15$ \\
Sensing radius [m]                          & $3.5$   & $1.1$ \\
Communication range [m]                     & $52.5$  & $3.6$ \\
Consensus radius $R$ [m]                    & $7.0$   & $1.0$ \\
Maximum velocity $v_{\max}$ [m/s]           & $7.0$   & $0.2$ \\
Maximum acceleration $a_{\max}$ [m/s$^2$]   & $7.0$   & $0.2$ \\
Spawn range [m]                             & $\pm35$ & $\pm2.4$ \\
\bottomrule
\end{tabular}
\caption{Benchmark settings used in all experiments.}
\label{tab:env}
\end{table}

\begin{figure*}[t]
\centering

\begin{subfigure}[b]{0.32\textwidth}
    \centering
    \includegraphics[width=0.92\linewidth]{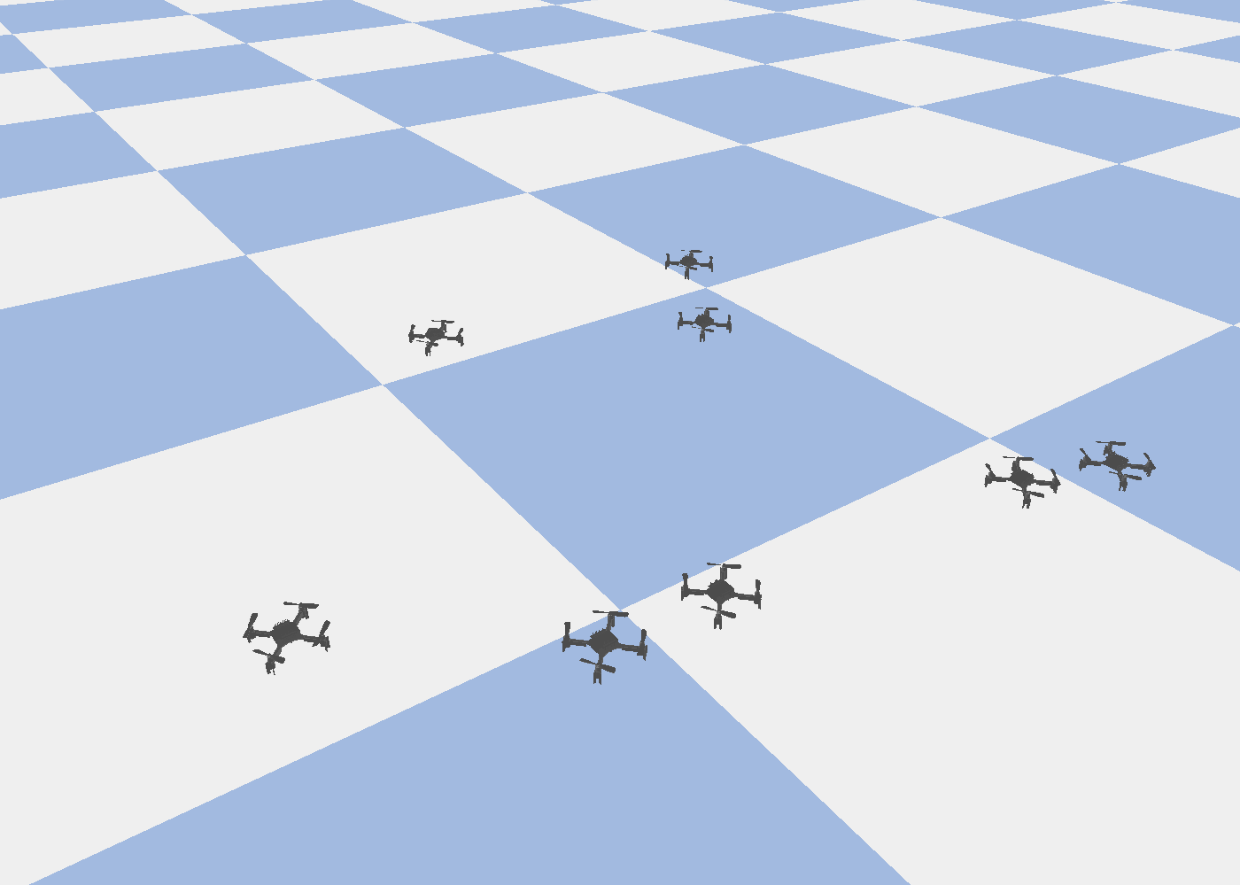}
 
    \vspace{0.55cm} 
    \caption{Quadrotor task.}
\end{subfigure}\hfill
\begin{subfigure}[b]{0.32\textwidth}
    \centering
    \includegraphics[width=\linewidth]{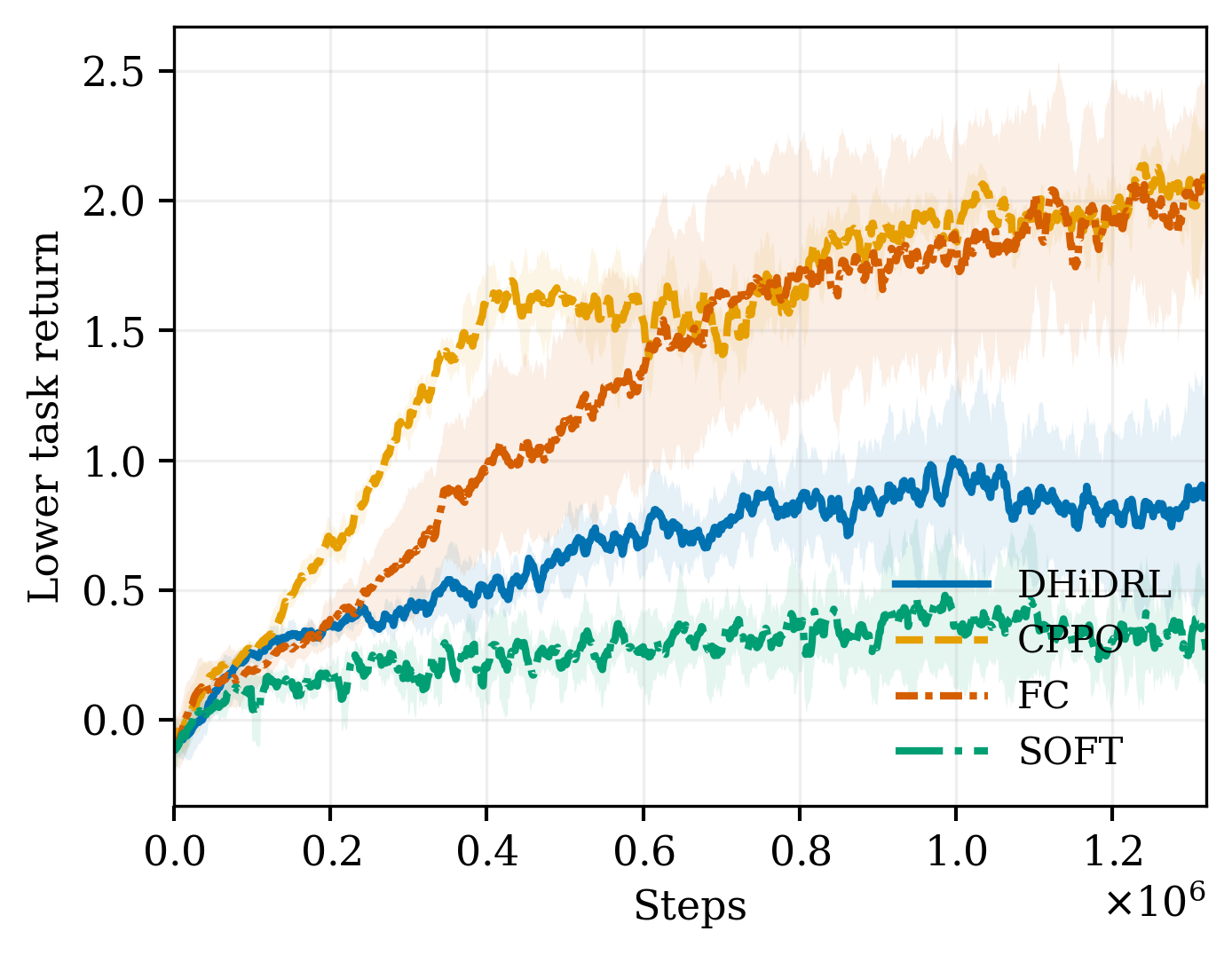}
    \caption{Consensus task return.}
\end{subfigure}\hfill
\begin{subfigure}[b]{0.32\textwidth}
    \centering
    \includegraphics[width=\linewidth]{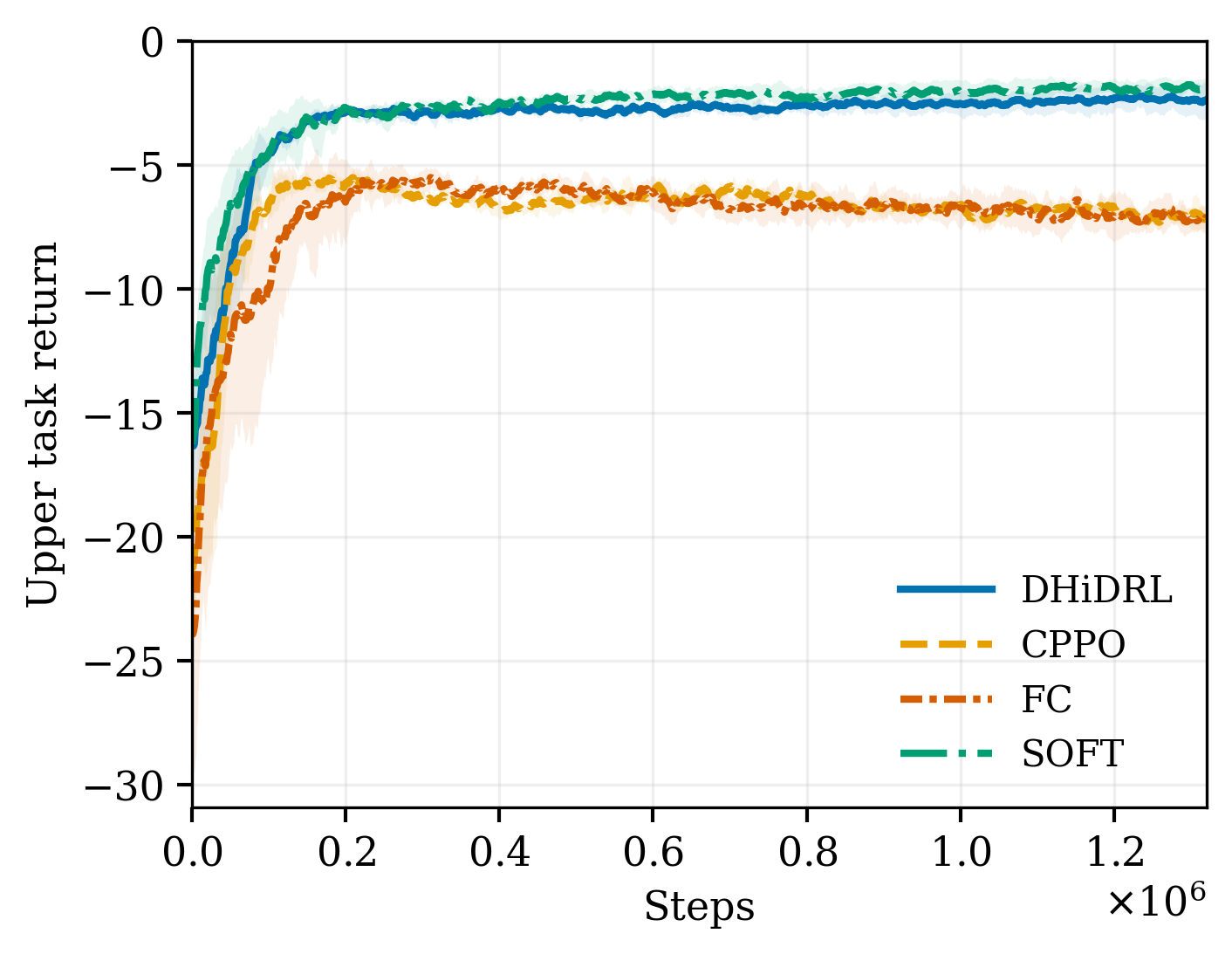}
    \caption{Communication budget return.}
\end{subfigure}

\vspace{0.8em}

\begin{subfigure}[b]{0.32\textwidth}
    \centering
    \includegraphics[width=0.95\linewidth]{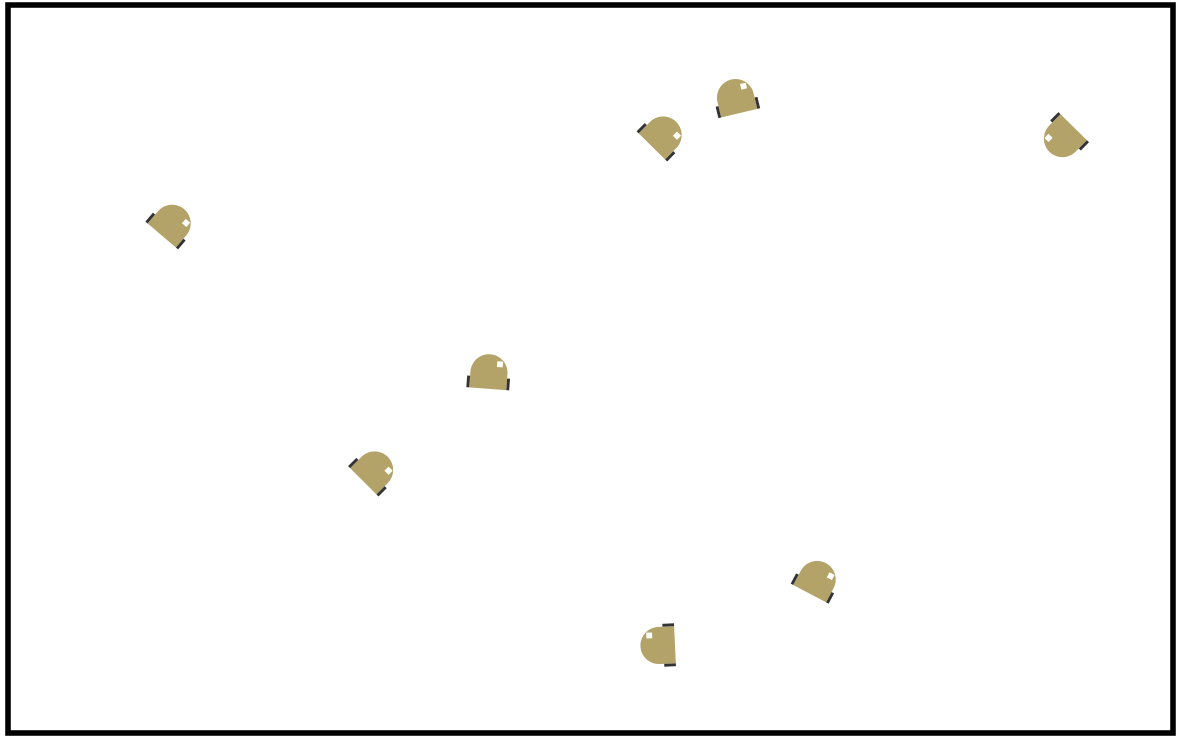}
    \vspace{0.55cm} 
    \caption{Robotarium task.}
\end{subfigure}\hfill
\begin{subfigure}[b]{0.32\textwidth}
    \centering
    \includegraphics[width=\linewidth]{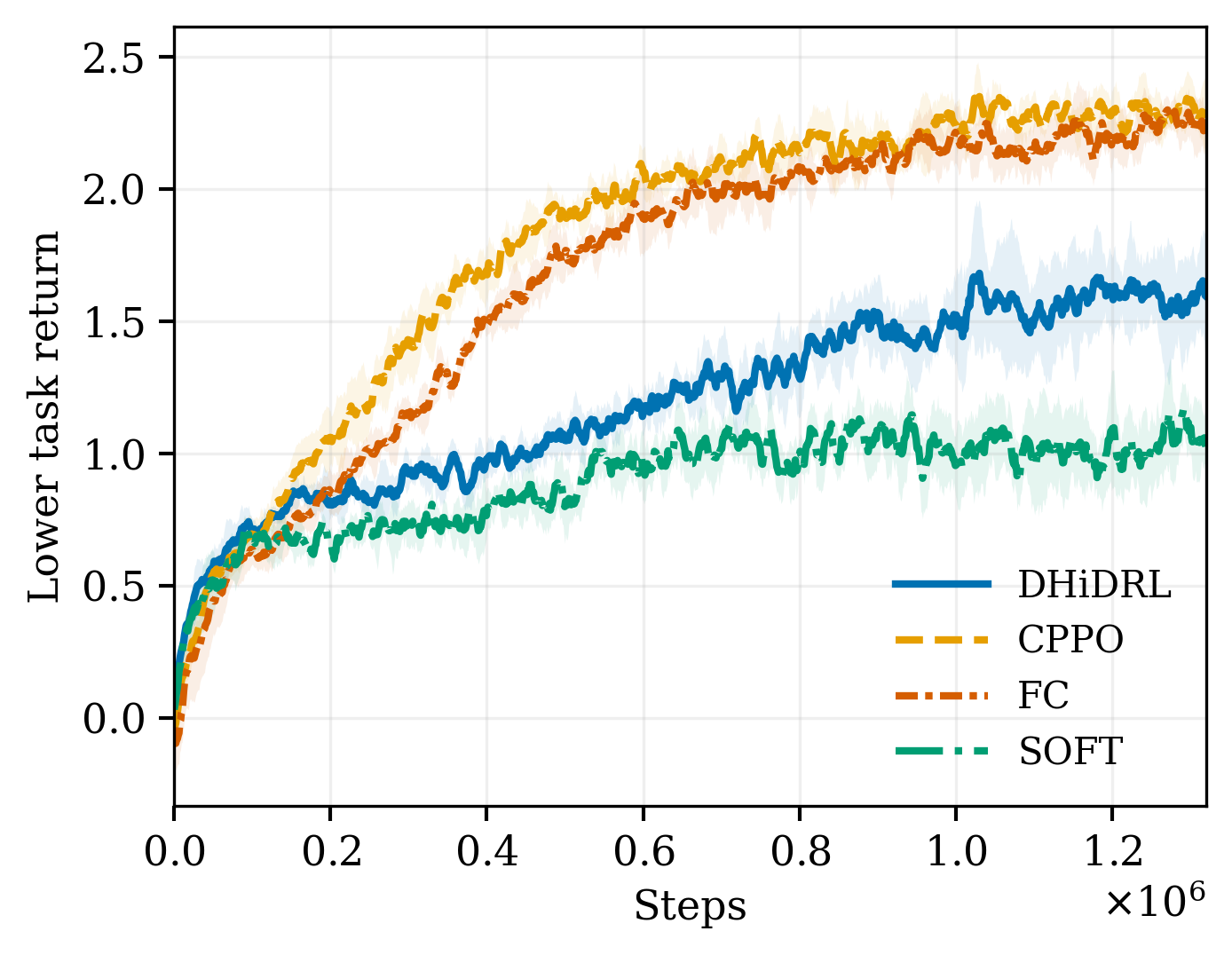}
    \caption{Consensus task return.}
\end{subfigure}\hfill
\begin{subfigure}[b]{0.32\textwidth}
    \centering
    \includegraphics[width=\linewidth]{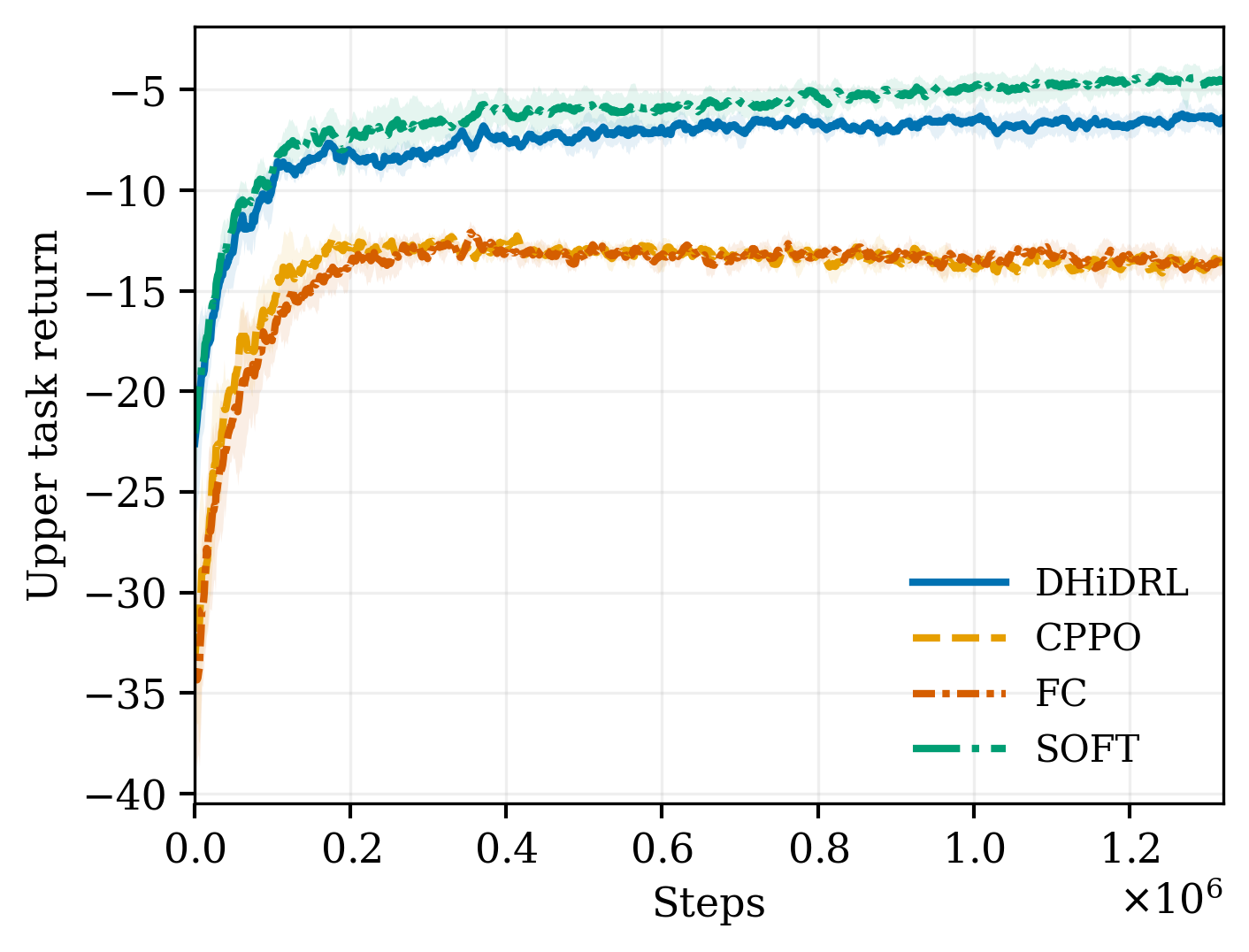}
    \caption{Communication budget return.}
\end{subfigure}

\caption{Training results for the quadrotor and Robotarium benchmarks with $N=8$. Fig. (a) and (d) show representative task snapshots. Fig. (b) and (e) show the consensus task return, while Fig. (c) and (f) show the communication budget return.}
\label{fig:training_curves}
\end{figure*}

Figure~\ref{fig:training_curves} shows the training results for the Quadrotor and Robotarium benchmarks with $N=8$, including the lower-level consensus return and upper-level communication return. The curves show the mean over five independent training runs, and the shaded regions indicate the 95\% confidence intervals. Across both benchmarks, the training curves of all methods converge within the allotted training
budget; the shaded regions reflect variability across training seeds, whose effect on the evaluated
policies is discussed in the main text.

\section{Detailed Performance and Communication Cost}\label{app:comm}
Tables~\ref{tab:app_rob}--\ref{tab:app_comm} report all metrics with standard deviations, including the communication cost over a fixed horizon.

\subsection{Reliability per Requirement}\label{app:rel}
Tables~\ref{tab:app_rel_rob}--\ref{tab:app_rel_drone_out} give the rate and the worst-seed bound of
each requirement in the nominal and outage scenarios. Under the outage, the connectivity bound until
consensus of DHiDRL decreases (e.g., to 0.27 in the Robotarium environment at $N=8$). This criterion
allows no recovery time, and FC and CPPO reach consensus before the outage starts in most episodes
(Exp.\ column), so it does not measure recovery; recovery is reported in the main text.

\subsection{Sensitivity Analyses}\label{app:sens}
Table~\ref{tab:app_tol} reports the consensus rate for consensus tolerances $\tau\in\{1.0,1.05,1.1,1.2\}$.
The tolerance mainly affects DHiDRL and SOFT, whose unsuccessful episodes are often near misses; with
$\tau=1.0$, the consensus rate of DHiDRL is 62.9\%, 98.7\%, and 71.5\% (Robotarium) and 98.2\%, 82.1\%,
and 56.0\% (quadrotor) for $N=4,6,8$, while FC and CPPO are almost unaffected. The ranking of the
methods is the same for every tolerance. Tables~\ref{tab:app_safe_rob} and~\ref{tab:app_safe_drone}
repeat the safety analysis for smaller violation thresholds. In the Robotarium environment, the share
of safe episodes increases only moderately when the threshold is reduced to the contact distance
(e.g., from 18.9\% to 31.3\% for DHiDRL and from 24.3\% to 37.3\% for CPPO at $N=8$), so contact-level
approaches are common for all methods; in the quadrotor environment, contact is rare.

\begin{table*}[t]
\centering
\caption{Detailed performance in the Robotarium environment (nominal operation). Mean $\pm$ s.d.\ over five training seeds.}
\label{tab:app_rob}
\renewcommand{\arraystretch}{1.1}
\setlength{\tabcolsep}{4pt}
\footnotesize
\begin{tabular}{c l | c c c c c}
\hline
$N$ & Method & Cons. (\%) & $T_c$ (s) & $R_l$ (\%) & $V_r$ (agent-s/s) & $B$ (1/s) \\
\hline
 \multirow{4}{*}{4} & DHiDRL & 77.6 $\pm$ 25.0 & 17.8 $\pm$ 3.6 & 49.8 $\pm$ 10.8 & 0.046 $\pm$ 0.019 & 1.447 $\pm$ 0.432 \\
  & FC & 100.0 $\pm$ 0.0 & 9.6 $\pm$ 0.2 & 100.0 $\pm$ 0.0 & 0.044 $\pm$ 0.009 & 3.651 $\pm$ 0.012 \\
  & CPPO & 100.0 $\pm$ 0.0 & 9.8 $\pm$ 0.2 & 100.0 $\pm$ 0.0 & 0.051 $\pm$ 0.009 & 3.626 $\pm$ 0.021 \\
  & SOFT & 66.8 $\pm$ 42.2 & 15.3 $\pm$ 6.6 & 43.5 $\pm$ 17.7 & 0.040 $\pm$ 0.020 & 1.223 $\pm$ 0.684 \\
\hline
 \multirow{4}{*}{6} & DHiDRL & 99.7 $\pm$ 0.4 & 17.7 $\pm$ 2.2 & 55.0 $\pm$ 11.3 & 0.150 $\pm$ 0.017 & 4.266 $\pm$ 1.029 \\
  & FC & 100.0 $\pm$ 0.0 & 12.4 $\pm$ 0.1 & 100.0 $\pm$ 0.0 & 0.195 $\pm$ 0.023 & 8.417 $\pm$ 0.035 \\
  & CPPO & 100.0 $\pm$ 0.0 & 12.4 $\pm$ 0.3 & 100.0 $\pm$ 0.0 & 0.196 $\pm$ 0.021 & 8.411 $\pm$ 0.060 \\
  & SOFT & 59.5 $\pm$ 37.0 & 21.2 $\pm$ 4.5 & 34.0 $\pm$ 12.6 & 0.136 $\pm$ 0.038 & 2.104 $\pm$ 0.944 \\
\hline
 \multirow{5}{*}{8} & DHiDRL & 92.7 $\pm$ 15.0 & 17.9 $\pm$ 1.1 & 53.1 $\pm$ 2.6 & 0.290 $\pm$ 0.032 & 7.242 $\pm$ 0.846 \\
  & FC & 100.0 $\pm$ 0.0 & 13.4 $\pm$ 0.0 & 100.0 $\pm$ 0.0 & 0.456 $\pm$ 0.043 & 15.202 $\pm$ 0.018 \\
  & CPPO & 100.0 $\pm$ 0.0 & 13.6 $\pm$ 0.1 & 100.0 $\pm$ 0.0 & 0.381 $\pm$ 0.011 & 15.231 $\pm$ 0.029 \\
  & SOFT & 79.8 $\pm$ 23.2 & 20.1 $\pm$ 1.5 & 41.5 $\pm$ 1.5 & 0.295 $\pm$ 0.043 & 4.995 $\pm$ 0.608 \\
  & Expo-CPPO$^{\dagger}$ & 83.5 $\pm$ 7.9 & 25.2 $\pm$ 1.1 & 23.9 $\pm$ 0.0 & 0.371 $\pm$ 0.028 & 3.096 $\pm$ 0.123 \\
\hline
 \multirow{5}{*}{16} & DHiDRL & 87.7 $\pm$ 10.2 & 23.3 $\pm$ 1.0 & 61.5 $\pm$ 4.2 & 1.571 $\pm$ 0.036 & 32.984 $\pm$ 2.950 \\
  & FC & 91.7 $\pm$ 18.5 & 16.3 $\pm$ 0.7 & 100.0 $\pm$ 0.0 & 2.008 $\pm$ 0.289 & 58.221 $\pm$ 4.603 \\
  & CPPO & 2.2 $\pm$ 2.2 & 30.7 $\pm$ 5.9 & 100.0 $\pm$ 0.0 & 1.204 $\pm$ 0.071 & 46.714 $\pm$ 2.265 \\
  & SOFT & 79.1 $\pm$ 11.1 & 28.0 $\pm$ 1.9 & 65.3 $\pm$ 3.0 & 1.581 $\pm$ 0.034 & 32.716 $\pm$ 1.785 \\
  & Expo-CPPO$^{\dagger}$ & 0.4 $\pm$ 0.3 & 36.1 $\pm$ 1.8 & 11.7 $\pm$ 0.0 & 1.263 $\pm$ 0.079 & 6.028 $\pm$ 0.260 \\
\hline
\end{tabular}

\vspace{2pt}
\begin{minipage}{0.97\textwidth}
\footnotesize
$V_r$: time-averaged number of agents closer than $d_{\mathrm{safe}}$ to another agent. Under the communication outage, the consensus rate of every method changes by at most 2.6 percentage points and $B$ by at most 6\%. $^{\dagger}$As in Table~1.
\end{minipage}
\end{table*}

\begin{table*}[t]
\centering
\caption{Detailed performance in the quadrotor environment (nominal operation). Entries as in Table~\ref{tab:app_rob}.}
\label{tab:app_drone}
\renewcommand{\arraystretch}{1.1}
\setlength{\tabcolsep}{4pt}
\footnotesize
\begin{tabular}{c l | c c c c c}
\hline
$N$ & Method & Cons. (\%) & $T_c$ (s) & $R_l$ (\%) & $V_r$ (agent-s/s) & $B$ (1/s) \\
\hline
 \multirow{4}{*}{4} & DHiDRL & 99.1 $\pm$ 0.8 & 6.8 $\pm$ 1.2 & 59.7 $\pm$ 7.2 & 0.053 $\pm$ 0.010 & 1.009 $\pm$ 0.160 \\
  & FC & 99.9 $\pm$ 0.1 & 5.4 $\pm$ 0.5 & 100.0 $\pm$ 0.0 & 0.051 $\pm$ 0.008 & 1.822 $\pm$ 0.058 \\
  & CPPO & 100.0 $\pm$ 0.0 & 4.5 $\pm$ 0.1 & 100.0 $\pm$ 0.0 & 0.076 $\pm$ 0.012 & 1.940 $\pm$ 0.025 \\
  & SOFT & 83.2 $\pm$ 21.9 & 9.0 $\pm$ 3.8 & 44.9 $\pm$ 7.1 & 0.072 $\pm$ 0.079 & 0.649 $\pm$ 0.146 \\
\hline
 \multirow{4}{*}{6} & DHiDRL & 90.6 $\pm$ 13.7 & 12.7 $\pm$ 3.1 & 56.6 $\pm$ 13.8 & 0.127 $\pm$ 0.039 & 1.922 $\pm$ 0.662 \\
  & FC & 99.9 $\pm$ 0.2 & 6.9 $\pm$ 0.4 & 100.0 $\pm$ 0.0 & 0.174 $\pm$ 0.027 & 4.185 $\pm$ 0.053 \\
  & CPPO & 99.9 $\pm$ 0.1 & 5.7 $\pm$ 0.4 & 100.0 $\pm$ 0.0 & 0.232 $\pm$ 0.021 & 4.447 $\pm$ 0.096 \\
  & SOFT & 97.7 $\pm$ 0.5 & 10.9 $\pm$ 0.5 & 41.7 $\pm$ 5.4 & 0.111 $\pm$ 0.007 & 1.393 $\pm$ 0.253 \\
\hline
 \multirow{5}{*}{8} & DHiDRL & 82.2 $\pm$ 22.3 & 10.9 $\pm$ 4.0 & 48.1 $\pm$ 5.8 & 0.271 $\pm$ 0.058 & 2.974 $\pm$ 0.825 \\
  & FC & 99.9 $\pm$ 0.1 & 5.4 $\pm$ 0.5 & 100.0 $\pm$ 0.0 & 0.447 $\pm$ 0.086 & 8.306 $\pm$ 0.292 \\
  & CPPO & 100.0 $\pm$ 0.0 & 5.4 $\pm$ 0.1 & 100.0 $\pm$ 0.0 & 0.321 $\pm$ 0.023 & 8.271 $\pm$ 0.071 \\
  & SOFT & 53.1 $\pm$ 34.2 & 12.9 $\pm$ 4.3 & 45.4 $\pm$ 4.4 & 0.198 $\pm$ 0.095 & 2.370 $\pm$ 0.601 \\
  & Expo-CPPO$^{\dagger}$ & 93.6 $\pm$ 5.0 & 13.1 $\pm$ 2.9 & 23.9 $\pm$ 0.0 & 0.426 $\pm$ 0.034 & 1.471 $\pm$ 0.131 \\
\hline
\end{tabular}

\vspace{2pt}
\begin{minipage}{0.97\textwidth}
\footnotesize
Under the communication outage, the consensus rate of every method changes by at most 1.6 percentage points and $B$ by at most 2\%. $^{\dagger}$As in Table~1.
\end{minipage}
\end{table*}

\begin{table*}[t]
\centering
\caption{Communication cost (nominal operation). $B$: cost per second; $B^{c}_{\mathrm{tot}}$: total cost per successful consensus task; $B_{\mathrm{hor}}$: total cost over the fixed horizon; $B_{\mathrm{tot}}/\mathrm{Cons.}$: total cost over all episodes divided by the consensus rate (cost per success including failed episodes). Means over five training seeds.}
\label{tab:app_comm}
\renewcommand{\arraystretch}{1.05}
\setlength{\tabcolsep}{4pt}
\footnotesize
\begin{tabular}{c l | c c c c | c c c c}
\hline
 & & \multicolumn{4}{c|}{Robotarium} & \multicolumn{4}{c}{Quadrotor} \\
$N$ & Method & $B$ & $B^{c}_{\mathrm{tot}}$ & $B_{\mathrm{hor}}$ & $B_{\mathrm{tot}}/\mathrm{Cons.}$ & $B$ & $B^{c}_{\mathrm{tot}}$ & $B_{\mathrm{hor}}$ & $B_{\mathrm{tot}}/\mathrm{Cons.}$ \\
\hline
 \multirow{4}{*}{4} & DHiDRL & 1.45 & 26.2 & 40.7 & 41.4 & 1.01 & 6.9 & 17.2 & 7.2 \\
  & FC & 3.65 & 39.0 & 61.3 & 39.0 & 1.82 & 10.3 & 29.3 & 10.4 \\
  & CPPO & 3.63 & 39.5 & 57.0 & 39.5 & 1.94 & 9.2 & 26.2 & 9.2 \\
  & SOFT & 1.22 & 22.0 & 34.3 & 40.4 & 0.65 & 5.5 & 15.1 & 9.9 \\
\hline
 \multirow{4}{*}{6} & DHiDRL & 4.27 & 76.0 & 106.7 & 76.4 & 1.92 & 23.1 & 46.7 & 27.9 \\
  & FC & 8.42 & 109.8 & 162.3 & 109.8 & 4.18 & 29.7 & 72.8 & 29.7 \\
  & CPPO & 8.41 & 109.4 & 161.7 & 109.4 & 4.45 & 26.0 & 71.7 & 26.0 \\
  & SOFT & 2.10 & 51.1 & 72.6 & 102.5 & 1.39 & 14.8 & 31.4 & 15.8 \\
\hline
 \multirow{5}{*}{8} & DHiDRL & 7.24 & 132.6 & 198.1 & 149.9 & 2.97 & 31.1 & 71.3 & 46.7 \\
  & FC & 15.20 & 209.5 & 304.3 & 209.5 & 8.31 & 44.9 & 125.6 & 45.0 \\
  & CPPO & 15.23 & 212.5 & 329.3 & 212.5 & 8.27 & 45.2 & 129.0 & 45.2 \\
  & SOFT & 5.00 & 107.1 & 161.4 & 151.6 & 2.37 & 32.0 & 79.7 & 106.4 \\
  & Expo-CPPO$^{\dagger}$ & 3.10 & 79.9 & 105.1 & 105.6 & 1.47 & 18.5 & 38.4 & 21.5 \\
\hline
 \multirow{5}{*}{16} & DHiDRL & 32.98 & 780.4 & 1068.3 & 932.7 &  &  &  &  \\
  & FC & 58.22 & 978.4 & 1381.3 & 1148.9 &  &  &  &  \\
  & CPPO & 46.71 & 1687.7$^{\ddagger}$ & 2297.5 & -- &  &  &  &  \\
  & SOFT & 32.72 & 946.4 & 1228.5 & 1281.4 &  &  &  &  \\
  & Expo-CPPO$^{\dagger}$ & 6.03 & 205.9$^{\ddagger}$ & 298.2 & -- &  &  &  &  \\
\hline
\end{tabular}
\vspace{1pt}
\begin{minipage}{0.97\textwidth}
\footnotesize
Under the communication outage, these quantities change by at most 3\% for DHiDRL, FC, and CPPO. $^{\dagger}$As in Table~1. $^{\ddagger}$Fewer than 5\% of episodes reach consensus.
\end{minipage}
\end{table*}

\begin{table}[t]
\centering
\caption{Reliability per requirement, Robotarium, nominal.}
\label{tab:app_rel_rob}
\renewcommand{\arraystretch}{1.05}
\setlength{\tabcolsep}{2.5pt}
\scriptsize
\begin{tabular}{c l | c c | c c | c c | c}
\hline
 & & \multicolumn{2}{c|}{Consensus} & \multicolumn{2}{c|}{Safety} & \multicolumn{2}{c|}{Connectivity} & \\
$N$ & Method & (\%) & $p_L$ & (\%) & $p_L$ & (\%) & $p_L$ & Viol.\ (\%) \\
\hline
 \multirow{4}{*}{4} & DHiDRL & 77.6 & 0.369 & 78.4 & 0.612 & 99.5 & 0.961 & 2.3 \\
  & FC & 100.0 & 0.990 & 86.2 & 0.776 & 100.0 & 0.990 & 2.2 \\
  & CPPO & 100.0 & 0.990 & 87.6 & 0.762 & 100.0 & 0.990 & 2.5 \\
  & SOFT & 66.8 & 0.023 & 81.7 & 0.678 & 57.5 & 0.003 & 2.0 \\
\hline
 \multirow{4}{*}{6} & DHiDRL & 99.7 & 0.974 & 51.7 & 0.389 & 98.2 & 0.940 & 7.2 \\
  & FC & 100.0 & 0.990 & 53.1 & 0.438 & 100.0 & 0.990 & 9.1 \\
  & CPPO & 100.0 & 0.990 & 52.9 & 0.461 & 100.0 & 0.990 & 9.1 \\
  & SOFT & 59.5 & 0.005 & 45.1 & 0.375 & 9.7 & 0.000 & 6.6 \\
\hline
 \multirow{5}{*}{8} & DHiDRL & 92.7 & 0.612 & 18.9 & 0.135 & 90.8 & 0.823 & 13.4 \\
  & FC & 100.0 & 0.990 & 22.4 & 0.163 & 100.0 & 0.990 & 19.1 \\
  & CPPO & 100.0 & 0.990 & 24.3 & 0.181 & 100.0 & 0.990 & 16.8 \\
  & SOFT & 79.8 & 0.343 & 14.5 & 0.093 & 7.1 & 0.000 & 13.6 \\
  & Expo-CPPO$^{\dagger}$ & 83.5 & 0.692 & 11.7 & 0.067 & 0.0 & 0.000 & 16.6 \\
\hline
 \multirow{5}{*}{16} & DHiDRL & 87.7 & 0.705 & 0.0 & 0.000 & 94.8 & 0.815 & 50.3 \\
  & FC & 91.7 & 0.538 & 0.6 & 0.000 & 100.0 & 0.990 & 51.2 \\
  & CPPO & 2.2 & 0.000 & 0.0 & 0.000 & 100.0 & 0.990 & 44.7 \\
  & SOFT & 79.1 & 0.588 & 0.0 & 0.000 & 95.9 & 0.845 & 51.0 \\
  & Expo-CPPO$^{\dagger}$ & 0.4 & 0.000 & 0.0 & 0.000 & 0.0 & 0.000 & 45.3 \\
\hline
\end{tabular}
\vspace{1pt}
\begin{minipage}{\columnwidth}
\scriptsize
(\%): share of episodes in which the requirement holds until consensus (mean over seeds); $p_L$: worst-seed 95\% lower bound. Viol.: share of time steps until consensus in which at least one pair of agents is closer than
$d_{\mathrm{safe}}$.
\end{minipage}
\end{table}

\begin{table}[t]
\centering
\caption{Reliability per requirement, Robotarium, communication outage.}
\label{tab:app_rel_rob_out}
\renewcommand{\arraystretch}{1.05}
\setlength{\tabcolsep}{2.5pt}
\scriptsize
\begin{tabular}{c l | c c | c c | c c | c}
\hline
 & & \multicolumn{2}{c|}{Consensus} & \multicolumn{2}{c|}{Safety} & \multicolumn{2}{c|}{Connectivity} & \\
$N$ & Method & (\%) & $p_L$ & (\%) & $p_L$ & (\%) & $p_L$ & Exp.\ (\%) \\
\hline
 \multirow{4}{*}{4} & DHiDRL & 79.3 & 0.392 & 78.1 & 0.660 & 60.3 & 0.382 & 62.7 \\
  & FC & 100.0 & 0.990 & 85.9 & 0.776 & 98.9 & 0.970 & 6.7 \\
  & CPPO & 100.0 & 0.990 & 87.3 & 0.765 & 98.7 & 0.965 & 8.8 \\
  & SOFT & 66.9 & 0.023 & 81.3 & 0.667 & 37.7 & 0.003 & 68.3 \\
\hline
 \multirow{4}{*}{6} & DHiDRL & 99.9 & 0.984 & 50.1 & 0.379 & 48.8 & 0.285 & 68.0 \\
  & FC & 100.0 & 0.990 & 52.7 & 0.434 & 96.7 & 0.940 & 23.7 \\
  & CPPO & 100.0 & 0.990 & 53.2 & 0.461 & 96.9 & 0.936 & 23.1 \\
  & SOFT & 59.1 & 0.005 & 43.7 & 0.337 & 4.1 & 0.000 & 89.2 \\
\hline
 \multirow{5}{*}{8} & DHiDRL & 93.1 & 0.636 & 17.7 & 0.129 & 37.3 & 0.269 & 71.7 \\
  & FC & 100.0 & 0.990 & 22.5 & 0.163 & 97.7 & 0.948 & 34.9 \\
  & CPPO & 100.0 & 0.990 & 24.4 & 0.184 & 97.5 & 0.948 & 35.8 \\
  & SOFT & 77.2 & 0.301 & 13.1 & 0.082 & 3.2 & 0.000 & 84.3 \\
  & Expo-CPPO$^{\dagger}$ & 81.8 & 0.685 & 9.9 & 0.056 & 0.0 & 0.000 & 92.7 \\
\hline
 \multirow{5}{*}{16} & DHiDRL & 87.2 & 0.688 & 0.0 & 0.000 & 20.2 & 0.076 & 97.8 \\
  & FC & 91.7 & 0.538 & 0.4 & 0.000 & 99.3 & 0.979 & 74.3 \\
  & CPPO & 1.6 & 0.001 & 0.0 & 0.000 & 99.3 & 0.979 & 100.0 \\
  & SOFT & 78.4 & 0.534 & 0.0 & 0.000 & 29.5 & 0.175 & 99.9 \\
  & Expo-CPPO$^{\dagger}$ & 0.6 & 0.000 & 0.0 & 0.000 & 0.0 & 0.000 & 100.0 \\
\hline
\end{tabular}
\vspace{1pt}
\begin{minipage}{\columnwidth}
\scriptsize
Entries as in Table~\ref{tab:app_rel_rob}. Exp.: share of episodes in which the outage starts before consensus. The connectivity column allows no recovery time after the outage.
\end{minipage}
\end{table}

\begin{table}[t]
\centering
\caption{Reliability per requirement, quadrotor, nominal.}
\label{tab:app_rel_drone}
\renewcommand{\arraystretch}{1.05}
\setlength{\tabcolsep}{2.5pt}
\scriptsize
\begin{tabular}{c l | c c | c c | c c | c}
\hline
 & & \multicolumn{2}{c|}{Consensus} & \multicolumn{2}{c|}{Safety} & \multicolumn{2}{c|}{Connectivity} & \\
$N$ & Method & (\%) & $p_L$ & (\%) & $p_L$ & (\%) & $p_L$ & Viol.\ (\%) \\
\hline
 \multirow{4}{*}{4} & DHiDRL & 99.1 & 0.961 & 72.6 & 0.595 & 99.3 & 0.952 & 2.6 \\
  & FC & 99.9 & 0.984 & 71.5 & 0.626 & 100.0 & 0.990 & 2.5 \\
  & CPPO & 100.0 & 0.990 & 71.0 & 0.592 & 100.0 & 0.990 & 3.7 \\
  & SOFT & 83.2 & 0.441 & 64.6 & 0.314 & 96.9 & 0.901 & 3.5 \\
\hline
 \multirow{4}{*}{6} & DHiDRL & 90.6 & 0.623 & 36.0 & 0.260 & 90.7 & 0.705 & 6.1 \\
  & FC & 99.9 & 0.984 & 38.7 & 0.276 & 100.0 & 0.990 & 8.3 \\
  & CPPO & 99.9 & 0.984 & 35.5 & 0.244 & 100.0 & 0.990 & 10.6 \\
  & SOFT & 97.7 & 0.948 & 31.5 & 0.225 & 53.6 & 0.102 & 5.4 \\
\hline
 \multirow{5}{*}{8} & DHiDRL & 82.2 & 0.444 & 8.3 & 0.050 & 72.3 & 0.415 & 12.4 \\
  & FC & 99.9 & 0.984 & 13.5 & 0.067 & 100.0 & 0.990 & 19.0 \\
  & CPPO & 100.0 & 0.990 & 17.8 & 0.105 & 100.0 & 0.990 & 14.7 \\
  & SOFT & 53.1 & 0.047 & 9.3 & 0.028 & 8.1 & 0.021 & 9.3 \\
  & Expo-CPPO$^{\dagger}$ & 93.6 & 0.841 & 1.7 & 0.001 & 0.0 & 0.000 & 18.6 \\
\hline
\end{tabular}
\vspace{1pt}
\begin{minipage}{\columnwidth}
\scriptsize
(\%): share of episodes in which the requirement holds until consensus (mean over seeds); $p_L$: worst-seed 95\% lower bound. Viol.: share of time steps until consensus in which at least one pair of agents is closer than
$d_{\mathrm{safe}}$.
\end{minipage}
\end{table}

\begin{table}[t]
\centering
\caption{Reliability per requirement, quadrotor, communication outage.}
\label{tab:app_rel_drone_out}
\renewcommand{\arraystretch}{1.05}
\setlength{\tabcolsep}{2.5pt}
\scriptsize
\begin{tabular}{c l | c c | c c | c c | c}
\hline
 & & \multicolumn{2}{c|}{Consensus} & \multicolumn{2}{c|}{Safety} & \multicolumn{2}{c|}{Connectivity} & \\
$N$ & Method & (\%) & $p_L$ & (\%) & $p_L$ & (\%) & $p_L$ & Exp.\ (\%) \\
\hline
 \multirow{4}{*}{4} & DHiDRL & 99.3 & 0.970 & 72.5 & 0.592 & 98.5 & 0.920 & 1.9 \\
  & FC & 99.9 & 0.984 & 71.5 & 0.626 & 100.0 & 0.990 & 0.1 \\
  & CPPO & 100.0 & 0.990 & 71.0 & 0.592 & 100.0 & 0.990 & 0.0 \\
  & SOFT & 81.7 & 0.434 & 62.6 & 0.291 & 80.1 & 0.585 & 27.7 \\
\hline
 \multirow{4}{*}{6} & DHiDRL & 91.4 & 0.623 & 32.9 & 0.244 & 71.7 & 0.282 & 32.4 \\
  & FC & 99.9 & 0.984 & 38.7 & 0.276 & 100.0 & 0.990 & 0.1 \\
  & CPPO & 99.9 & 0.984 & 35.5 & 0.244 & 99.9 & 0.984 & 0.1 \\
  & SOFT & 97.1 & 0.932 & 30.2 & 0.203 & 47.0 & 0.096 & 17.3 \\
\hline
 \multirow{5}{*}{8} & DHiDRL & 83.7 & 0.468 & 8.0 & 0.045 & 60.5 & 0.197 & 25.5 \\
  & FC & 99.9 & 0.984 & 13.5 & 0.067 & 100.0 & 0.990 & 0.1 \\
  & CPPO & 100.0 & 0.990 & 17.8 & 0.105 & 100.0 & 0.990 & 0.0 \\
  & SOFT & 52.7 & 0.042 & 6.9 & 0.026 & 5.3 & 0.000 & 52.4 \\
  & Expo-CPPO$^{\dagger}$ & 92.0 & 0.797 & 1.7 & 0.001 & 0.0 & 0.000 & 29.5 \\
\hline
\end{tabular}
\vspace{1pt}
\begin{minipage}{\columnwidth}
\scriptsize
Entries as in Table~\ref{tab:app_rel_rob}. Exp.: share of episodes in which the outage starts before consensus. The connectivity column allows no recovery time after the outage. 
\end{minipage}
\end{table}

\begin{table*}[t]
\centering
\caption{Consensus rate (\%) for a consensus region of radius $\tau R_{\mathrm{region}}$ (nominal operation). $\tau=1.2$ is the definition used in the main text. Means over five training seeds.}
\label{tab:app_tol}
\renewcommand{\arraystretch}{1.1}
\setlength{\tabcolsep}{4pt}
\footnotesize
\begin{tabular}{c l | c c c c | c c c c}
\hline
 & & \multicolumn{4}{c|}{Robotarium, $\tau$} & \multicolumn{4}{c}{Quadrotor, $\tau$} \\
$N$ & Method & 1.00 & 1.05 & 1.10 & 1.20 & 1.00 & 1.05 & 1.10 & 1.20 \\
\hline
 \multirow{4}{*}{4} & DHiDRL & 62.9 & 66.9 & 70.9 & 77.6 & 98.2 & 98.6 & 98.7 & 99.1 \\
  & FC & 100.0 & 100.0 & 100.0 & 100.0 & 99.7 & 99.8 & 99.9 & 99.9 \\
  & CPPO & 100.0 & 100.0 & 100.0 & 100.0 & 100.0 & 100.0 & 100.0 & 100.0 \\
  & SOFT & 52.1 & 56.5 & 62.3 & 66.8 & 79.3 & 80.3 & 81.4 & 83.2 \\
\hline
 \multirow{4}{*}{6} & DHiDRL & 98.7 & 99.5 & 99.7 & 99.7 & 82.1 & 84.9 & 88.1 & 90.6 \\
  & FC & 100.0 & 100.0 & 100.0 & 100.0 & 99.7 & 99.9 & 99.9 & 99.9 \\
  & CPPO & 100.0 & 100.0 & 100.0 & 100.0 & 99.7 & 99.8 & 99.8 & 99.9 \\
  & SOFT & 39.3 & 46.0 & 52.1 & 59.5 & 90.9 & 94.8 & 96.4 & 97.7 \\
\hline
 \multirow{5}{*}{8} & DHiDRL & 71.5 & 79.3 & 85.5 & 92.7 & 56.0 & 63.6 & 69.2 & 82.2 \\
  & FC & 100.0 & 100.0 & 100.0 & 100.0 & 99.5 & 99.6 & 99.7 & 99.9 \\
  & CPPO & 100.0 & 100.0 & 100.0 & 100.0 & 99.8 & 99.9 & 99.9 & 100.0 \\
  & SOFT & 51.9 & 61.1 & 69.2 & 79.8 & 31.4 & 36.3 & 42.3 & 53.1 \\
  & Expo-CPPO$^{\dagger}$ & 59.0 & 66.0 & 73.2 & 83.5 & 77.3 & 83.3 & 88.0 & 93.6 \\
\hline
 \multirow{5}{*}{16} & DHiDRL & 24.6 & 43.1 & 63.2 & 87.7 \\
  & FC & 90.5 & 91.0 & 91.1 & 91.7 \\
  & CPPO & 0.0 & 0.0 & 0.1 & 2.2 \\
  & SOFT & 10.3 & 24.7 & 42.1 & 79.1 \\
  & Expo-CPPO$^{\dagger}$ & 0.1 & 0.1 & 0.1 & 0.4 \\
\hline
\end{tabular}
\end{table*}

\begin{table*}[t]
\centering
\caption{Safety until consensus for violation thresholds $\sigma d_{\mathrm{safe}}$, Robotarium (nominal). $\sigma=0.733$ (0.11~m, one GRITSBot width) corresponds to physical contact.}
\label{tab:app_safe_rob}
\renewcommand{\arraystretch}{1.1}
\setlength{\tabcolsep}{3.5pt}
\footnotesize
\begin{tabular}{c l | c c | c c | c c | c c}
\hline
 & & \multicolumn{2}{c|}{$\sigma=1.00$} & \multicolumn{2}{c|}{$\sigma=0.90$} & \multicolumn{2}{c|}{$\sigma=0.80$} & \multicolumn{2}{c}{$\sigma=0.733$} \\
$N$ & Method & Safe (\%) & $p_L$ & Safe (\%) & $p_L$ & Safe (\%) & $p_L$ & Safe (\%) & $p_L$ \\
\hline
 \multirow{4}{*}{4} & DHiDRL & 78.4 & 0.612 & 80.4 & 0.657 & 81.7 & 0.674 & 83.3 & 0.709 \\
  & FC & 86.2 & 0.776 & 87.4 & 0.780 & 89.3 & 0.805 & 90.2 & 0.815 \\
  & CPPO & 87.6 & 0.762 & 89.0 & 0.790 & 90.5 & 0.812 & 91.2 & 0.826 \\
  & SOFT & 81.7 & 0.678 & 83.2 & 0.695 & 85.0 & 0.723 & 86.1 & 0.733 \\
\hline
 \multirow{4}{*}{6} & DHiDRL & 51.7 & 0.389 & 55.9 & 0.441 & 60.0 & 0.468 & 63.1 & 0.488 \\
  & FC & 53.1 & 0.438 & 55.9 & 0.458 & 60.7 & 0.514 & 64.0 & 0.555 \\
  & CPPO & 52.9 & 0.461 & 57.7 & 0.501 & 63.0 & 0.551 & 64.9 & 0.565 \\
  & SOFT & 45.1 & 0.375 & 48.9 & 0.418 & 52.9 & 0.454 & 55.9 & 0.488 \\
\hline
 \multirow{5}{*}{8} & DHiDRL & 18.9 & 0.135 & 23.1 & 0.160 & 27.3 & 0.197 & 31.3 & 0.241 \\
  & FC & 22.4 & 0.163 & 25.9 & 0.194 & 30.3 & 0.225 & 34.3 & 0.256 \\
  & CPPO & 24.3 & 0.181 & 28.3 & 0.228 & 33.7 & 0.276 & 37.3 & 0.291 \\
  & SOFT & 14.5 & 0.093 & 17.4 & 0.114 & 21.6 & 0.160 & 24.7 & 0.190 \\
  & Expo-CPPO$^{\dagger}$ & 11.7 & 0.067 & 14.9 & 0.090 & 18.9 & 0.126 & 21.7 & 0.163 \\
\hline
\end{tabular}

\vspace{2pt}
\begin{minipage}{0.97\textwidth}
\footnotesize
Safe: no pair closer than $\sigma d_{\mathrm{safe}}$ until consensus (mean over seeds); $p_L$: worst-seed bound. At $N=16$, no method exceeds 2.7\% at any threshold. 
\end{minipage}
\end{table*}

\begin{table*}[t]
\centering
\caption{Safety until consensus for violation thresholds $\sigma d_{\mathrm{safe}}$, quadrotor (nominal). $\sigma=0.09$ (0.126~m, CF2X span) corresponds to physical contact.}
\label{tab:app_safe_drone}
\renewcommand{\arraystretch}{1.1}
\setlength{\tabcolsep}{3.5pt}
\footnotesize
\begin{tabular}{c l | c c | c c | c c | c c | c c}
\hline
 & & \multicolumn{2}{c|}{$\sigma=1.00$} & \multicolumn{2}{c|}{$\sigma=0.90$} & \multicolumn{2}{c|}{$\sigma=0.80$} & \multicolumn{2}{c|}{$\sigma=0.733$} & \multicolumn{2}{c}{$\sigma=0.09$} \\
$N$ & Method & Safe (\%) & $p_L$ & Safe (\%) & $p_L$ & Safe (\%) & $p_L$ & Safe (\%) & $p_L$ & Safe (\%) & $p_L$ \\
\hline
 \multirow{4}{*}{4} & DHiDRL & 72.6 & 0.595 & 75.4 & 0.636 & 77.7 & 0.660 & 79.4 & 0.685 & 97.7 & 0.944 \\
  & FC & 71.5 & 0.626 & 74.5 & 0.653 & 77.2 & 0.695 & 78.9 & 0.712 & 98.4 & 0.948 \\
  & CPPO & 71.0 & 0.592 & 73.9 & 0.619 & 77.7 & 0.667 & 79.7 & 0.681 & 98.4 & 0.952 \\
  & SOFT & 64.6 & 0.314 & 67.3 & 0.356 & 70.1 & 0.398 & 72.2 & 0.428 & 96.4 & 0.848 \\
\hline
 \multirow{4}{*}{6} & DHiDRL & 36.0 & 0.260 & 40.1 & 0.291 & 45.0 & 0.320 & 48.1 & 0.359 & 94.4 & 0.878 \\
  & FC & 38.7 & 0.276 & 43.7 & 0.320 & 48.4 & 0.353 & 51.4 & 0.389 & 93.9 & 0.878 \\
  & CPPO & 35.5 & 0.244 & 39.5 & 0.288 & 44.6 & 0.333 & 48.7 & 0.382 & 95.3 & 0.916 \\
  & SOFT & 31.5 & 0.225 & 36.0 & 0.272 & 41.0 & 0.304 & 45.3 & 0.353 & 94.0 & 0.893 \\
\hline
 \multirow{5}{*}{8} & DHiDRL & 8.3 & 0.050 & 10.3 & 0.070 & 13.9 & 0.093 & 16.0 & 0.111 & 85.5 & 0.787 \\
  & FC & 13.5 & 0.067 & 16.9 & 0.087 & 21.2 & 0.114 & 24.0 & 0.144 & 88.9 & 0.834 \\
  & CPPO & 17.8 & 0.105 & 21.5 & 0.147 & 26.3 & 0.181 & 29.5 & 0.209 & 91.3 & 0.856 \\
  & SOFT & 9.3 & 0.028 & 11.9 & 0.053 & 14.9 & 0.061 & 18.3 & 0.082 & 86.7 & 0.797 \\
  & Expo-CPPO$^{\dagger}$ & 1.7 & 0.001 & 2.9 & 0.005 & 4.3 & 0.005 & 4.7 & 0.007 & 69.9 & 0.548 \\
\hline
\end{tabular}

\vspace{2pt}
\begin{minipage}{0.97\textwidth}
\footnotesize
Entries as in Table~\ref{tab:app_safe_rob}. 
\end{minipage}
\end{table*}

\end{document}